\documentclass[12pt,a4paper]{article}
\usepackage[T1]{fontenc}
\usepackage{lmodern}
\usepackage{amsmath,amssymb,booktabs,longtable,array,graphicx,microtype}
\usepackage{enumitem,needspace,placeins,float}
\usepackage[a4paper,margin=25mm]{geometry}
\usepackage[numbers,sort&compress]{natbib}
\floatstyle{ruled}
\newfloat{algorithm}{htbp}{loa}
\floatname{algorithm}{Algorithm}
\usepackage[colorlinks=true,allcolors=blue]{hyperref}
\newcommand{\R}{\mathbb R}
\newcommand{\C}{\mathcal C}

\newcommand{\sphi}{\operatorname{sum}_{\phi}}
\newcommand{\pphi}{\operatorname{prod}_{\phi}}
\newcommand{\gnmse}{\operatorname{GNMSE}}
\newcommand{\nmse}{\operatorname{NMSE}}
\makeatletter
\let\inputtable\@@input
\makeatother
\hypersetup{
  pdftitle={Transferring Interpretable Arithmetic Skeletons Across Scientific Equations},
  pdfauthor={Boyan Liu},
  pdfsubject={Scientific machine learning and transferable arithmetic skeletons},
  pdfkeywords={scientific machine learning, structural transfer, architectural priors, interpretable neural networks, parameter efficiency, Kolmogorov-Arnold networks}
}
\title{Transferring Interpretable Arithmetic Skeletons Across Scientific Equations}
\author{Boyan Liu\\[0.4em]
  \normalsize School of Computer Science, University of Sheffield\\
  \normalsize Sheffield, United Kingdom\\
  \normalsize\href{mailto:BLiu61@sheffield.ac.uk}{BLiu61@sheffield.ac.uk}}
\date{}
\begin{document}
\maketitle
\begin{abstract}
Compact scientific approximators require architectures that capture how variables interact. We present a source-to-target framework that transfers interaction structures across scientific domains as a reusable finite bank of sparse neural architectures. Inspired by Kolmogorov-Arnold superposition, the framework represents multivariable interactions through sums and products connected by learnable unary functions. The architecture bank is constructed entirely from equations in other domains, without accessing the formula, samples or distribution of the target function. Its structures are then frozen, while unary functions are trained on target observations and validation selects an architecture. We introduce KS-inspired Interaction Envelope Synthesis (KS-IES), a clustering-and-merging constructor, and adapt three established structural methods as alternative constructors within the same framework. Experiments cover 80 equations across four held-out scientific domains and ten physics-informed partial differential equation problems. On the cross-domain benchmark, KS-IES achieves aggregate normalized test error of 9.949e-9, compared with 2.157e-7 for the baseline, using mean selected trainable parameter counts of 205.01 and 28,013.80, respectively. On the differential equation benchmark, its aggregate error is 37.40 times lower and its mean parameter count is 139.18 times smaller than the same baseline. These results demonstrate that interaction structures learned from other scientific domains can support accurate, parameter-efficient approximation with an explicit arithmetic organization.
\end{abstract}
\pagestyle{plain}

\section{Introduction}
Scientific modeling often requires predicting a scalar response from samples when the governing relationship is unknown or expensive to evaluate. An experimental scientist may seek a relationship between measured quantities; an engineer may need a surrogate for repeated simulation queries. Such models support workflows including black-box optimization \citep{golovin2017vizier} and analysis of experimentally characterized catalysts \citep{foppa2021materials}. Their practical value lies in what prediction enables, not in fitting an already available inexpensive formula. Known equations nevertheless provide controlled tests of representation and optimization because their reference values and evaluation supports are reproducible.

Prediction and equation recovery are distinct objectives. We target a compact scientific predictor with an inspectable arithmetic organization, while allowing its scalar responses to remain learned functions. The architectural question is how to obtain that organization without knowing the target formula or designing a new graph for every target. Scientific expressions suggest a source of reusable knowledge: different laws can share sums, products and nested interactions even when their variables, unary functions and physical meanings differ. What may transfer is this organization of computation, not the law itself or pretrained predictive weights.

Our central finding is that \emph{structures extracted from other scientific domains can form useful reusable architectural priors for compact learned approximators}. A prior here means a fixed family of permitted computation graphs. Each held-out domain is approximated using structures derived only from the other domains. Target samples subsequently fit the continuous parameters and select a member of the frozen bank. This separates source-side structural discovery from target-side numerical fitting, making discovery reusable across multiple target equations.

The Kolmogorov--Arnold superposition theorem motivates separating univariate functions from multivariable composition \citep{kolmogorov1957representation,arnold1957functions}. We adopt that viewpoint through learned unary maps with explicit sum and product interactions; products extend the architecture, and the finite model is not a direct implementation of the theorem. Dense univariate-edge networks make individual maps inspectable but can contain many of them: connecting two width-nine layers allocates 81 maps. Conversely, compiling a known expression supplies target-specific information unavailable in black-box regression. Target-specific compositional searches can discover structures from samples but repeat that search for each new problem. A frozen source-derived bank offers a different compromise: limited target-time architecture search over reusable sparse structures.

\begin{figure}[t]
\centering
\includegraphics[width=\textwidth]{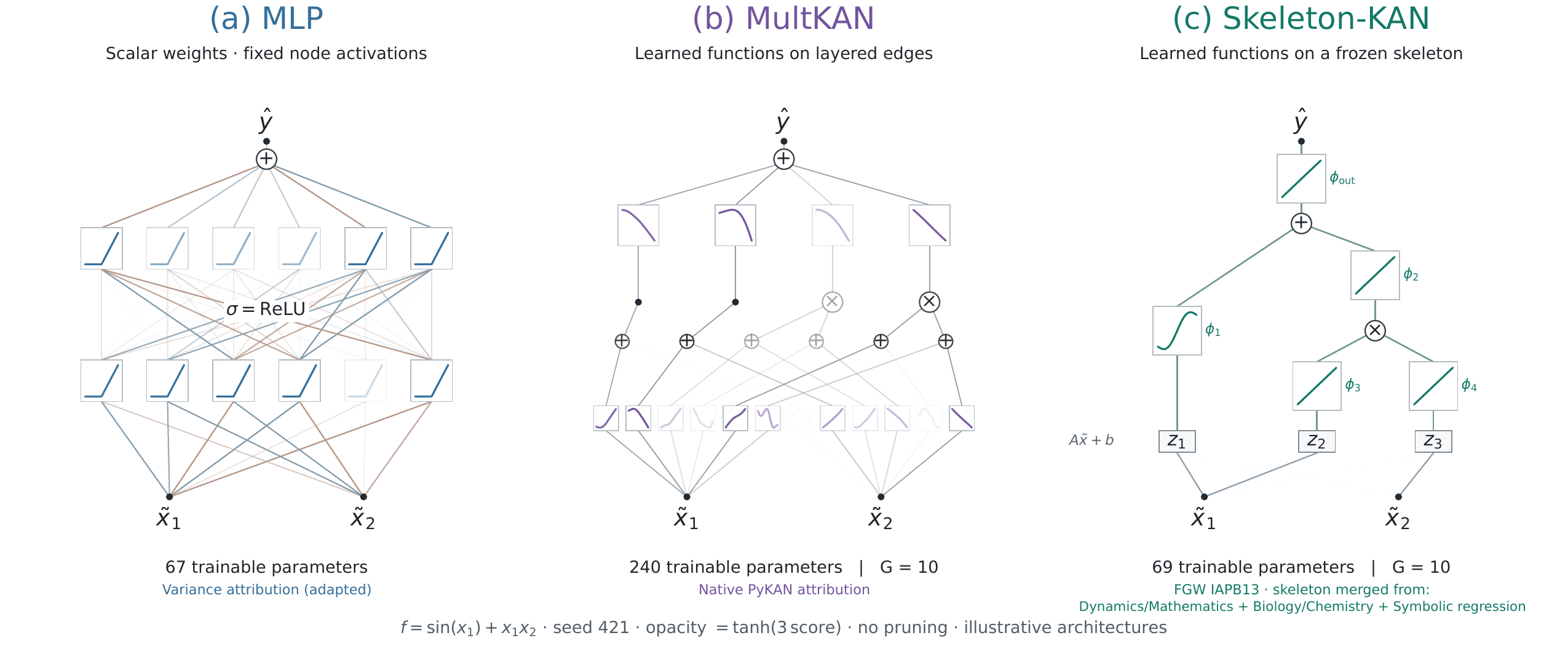}
\caption{Learned representations of $f(x_1,x_2)=\sin(x_1)+x_1x_2$: ReLU MLP $[2,6,6,1]$ (left), MultKAN $[2,[2,2],1]$ (middle), and Skeleton-KAN (right). IAPB13 is merged from Dynamics/Mathematics + Biology/Chemistry + Symbolic regression using the graph-clustering option in Section~\ref{sec:fgw-constructor}. Insets show fixed MLP activations and learned edge functions; opacity is variance attribution, not causal importance. These are seed-421 illustrative checkpoints with $G=10$, not benchmark-sweep winners. Appendix~\ref{app:illustration} gives their provenance.}
\label{fig:learned-network-comparison}
\end{figure}

Figure~\ref{fig:learned-network-comparison} contrasts the resulting representations. A multilayer perceptron (MLP) learns weights around fixed activations; a multiplicative Kolmogorov--Arnold network (MultKAN) learns functions on layered edges; Skeleton-KAN learns unary functions on a source-derived arithmetic graph. Our contributions are:
\begin{enumerate}[leftmargin=*]
\item \textbf{Reusable architectural priors across scientific domains.} We turn interaction structures from a different source dataset into a finite bank of sparse neural architectures. Construction receives no target formula, samples, evaluations or distribution. Source-domain sum/product motifs become available to new domains without requiring shared variables or analytic primitives.
\item \textbf{Small, parameter-efficient learned approximators.} We realize the structures with trainable unary functions and affine input routes. Connectivity is sparse before training, and source-derived map sharing reduces independently learned parameters. Matched experiments measure predictive error, selected parameter counts and forward operations separately.
\item \textbf{Structure clustering and merging aligned with superposition-inspired compositions.} We propose KS-inspired Interaction Envelope Synthesis (KS-IES), which merges compatible source structures into common interaction envelopes. Three further options adapt established structural methods, testing the framework beyond our proposed constructor rather than claiming those published cores as new algorithms.
\end{enumerate}

\paragraph{Organization} Section~\ref{sec:literature} reviews neural models, structural methods, transfer, optimization and physics-informed supervision. Section~\ref{sec:method} presents the framework, constructors, benchmarks and experimental protocols. Section~\ref{sec:numerical-results} reports numerical and structural results, including the discovery-replacement study. Section~\ref{sec:discussion} interprets the findings and their scope, and Section~\ref{sec:conclusion} concludes. Appendices supply exact allocation rules, extended results and reproduction commands.

\paragraph{Results at a glance} On all 80 transfer tasks, KS-IES reaches unfloored test geometric normalized mean squared error (GNMSE) $9.949\times10^{-9}$ with 205.01 mean selected parameters, versus $2.157\times10^{-7}$ and 28,013.80 for MLP. On PDE-10 the corresponding values are $1.530\times10^{-8}$ and 109.40, versus $5.721\times10^{-7}$ and 15,226.60. Equation-level wins/losses/ties against MLP are 42/38/0 and 9/1/0, respectively. These results support useful compact priors, not uniform superiority on every equation or exact symbolic recovery.

\section{Literature review}
\label{sec:literature}
\subsection{Neural models and compositional approximation}
Generalized additive models and neural additive models expose separately learned scalar effects \citep{hastie1986gam,agarwal2021nam}; projection pursuit instead learns smooth functions of linear projections \citep{friedman1981ppr}. GAMI-Net introduces structured pairwise interactions \citep{yang2021gaminet}. These precedents distinguish the flexibility of a scalar response from the organization of interactions. Affine projections also complicate interpretation: a learned route need not correspond to one physical variable.

KAN learns univariate edge functions in a layered network, with splines, pruning and grid refinement \citep{liu2024kan}. MultKAN adds multiplication nodes; its separate \emph{kanpiler} compiles known expressions into a layered model \citep{liu2024kan2}. MultKAN can be trained without formulas, but still requires width, depth and multiplication-layout choices. Compiling a known target and transferring structures from unrelated source equations are different architecture-construction protocols. Fourier multiplicative filter networks combine sinusoidal filters with hidden-state products \citep{fathony2021multiplicative}, providing another interaction-capable neural baseline.

Generic sparse arithmetic families offer a closer comparison than dense models alone. Sum-of-product neural networks (SOPNNs) learn univariate factors of individual coordinates \citep{lin2000sopnn}; low-rank separated neural networks (LRNNs) use learnable product-structured activations \citep{maharaj2026product}. These designs supply compositional biases without extracting a bank from source equations. They motivate controls that distinguish source-derived design from the broader value of sparsity and multiplication.

Symbolic Metamodels for Interpreting Black-Boxes Using Primitive Functions (SMPF) uses sparse superposition-inspired compositions, with genetic search over connectivity and primitive choices and gradient fitting of continuous parameters \citep{abroshan2023symbolic}. Shape Arithmetic Expressions (SHAREs) combines neural shape functions with arithmetic trees and target-specific outer genetic search \citep{kacprzyk2024shares}. SHAREs' transparent subclass restricts variable reuse and function nesting; arbitrary affine mixtures do not inherit its transparency guarantees. Neither method constructs the target-independent, reusable bank studied here. Our distinction is the source-to-target protocol, not arithmetic trees or learned unary functions themselves. Likewise, AI Feynman's target-specific symbolic discovery \citep{udrescu2020aifeynman} has a different output requirement from compact prediction.

Hierarchical Gaussian approximation theory \citep{mhaskar2016learning} and the relationship between arithmetic circuits and tensor decompositions \citep{cohen2016tensor} motivate compositional structure under specified function-class and architectural assumptions. Their bounds do not directly cover our finite, parameter-tied models. Pruning and $L_0$ regularization learn sparsity during fitting \citep{han2015learning,louizos2018learning}; weight decay constrains magnitude \citep{krogh1992simple}; residual connections change information paths \citep{he2016deep,he2016identity}. These are complementary mechanisms, not evidence that source-derived sparsity necessarily optimizes better.

\subsection{Expression structure, clustering and generalization}
Ordered tree edit distance quantifies changes between labeled trees; APTED efficiently computes this distance \citep{pawlik2016tree}. Fused Gromov--Wasserstein (FGW) compares attributed graphs using features and relational geometry and supplies graph barycenters \citep{vayer2019optimal,flamary2021pot}. Anti-unification constructs patterns admitting source expressions as substitution instances \citep{plotkin1970inductive,reynolds1970transformational}; ACUOS$^2$ handles associativity, commutativity, unit elements and order-sorted types \citep{alpuente2019acuos2}. A medoid, soft graph prototype or open generalizer is not automatically a finite neural architecture. Our alternatives therefore identify both the published core and the adapter producing an executable skeleton. KS-IES instead synthesizes envelopes directly in the neural composition representation.

\subsection{Cross-domain transfer}
Pretrained neural symbolic regression transfers an expression-generation procedure but conditions its target expression on new observations \citep{biggio2021nesymres}. Multi-task graph neural architecture search shares search knowledge across supervised graph tasks \citep{qin2023multitask}; GFT transfers a vocabulary of message-passing computation trees \citep{wang2024gft}. These establish precedents for reusable structural knowledge, but their graphs are not arithmetic decompositions of scientific scalar functions. We study a narrower transferred object: a finite, explicit architecture family derived from source equations, frozen before target observations, whose unary functions are learned anew. Broader model comparisons are retained in Appendix~\ref{app:extended-related}.

\subsection{Optimization and physics-informed supervision}
\label{sec:background}
For architecture $B$ with family $\mathcal F_B$ and fitted member $\widehat f_B$,
\begin{equation}
\mathcal L_{\rm train}(\widehat f_B)=\inf_{g\in\mathcal F_B}\mathcal L_{\rm train}(g)+\Delta_{\rm opt},\qquad\Delta_{\rm opt}\geq0.
\label{eq:optimization-gap}
\end{equation}
L-BFGS approximates inverse-Hessian actions from stored parameter/gradient differences \citep{liu1989lbfgs,nocedal2006numerical}; it optimizes a specified model, not its graph. A small train--test gap does not identify $\Delta_{\rm opt}$. Nor does the superposition theorem specify which finite basis or structure achieves a chosen accuracy.

Physics-informed neural networks (PINNs) change supervision by minimizing differential residuals and prescribed boundary/initial errors \citep{raissi2019physics}. Automatic differentiation supplies input derivatives, analogous to the additional information used in derivative-based supervision \citep{czarnecki2017sobolev}. A PINN objective can use different sufficiently differentiable architectures; knowing a governing operator is distinct from knowing its solution. We therefore evaluate value regression and PDE solving separately, without attributing their differences to architecture alone.

\section{Method}
\label{sec:method}
\subsection{Superposition-inspired grammar and neural realization}
\label{sec:neural-grammar}
The representation separates two design decisions: which quantities interact, and which scalar transformations act on them. Generic unary maps remove dependence on a source equation's particular sine, reciprocal or other primitive, while explicit sums and products retain its arithmetic organization. Products are included to represent multiplicative interactions directly rather than requiring their numerical rediscovery through sums alone.
An interaction node owns a list of scalar child outputs and the unary maps on its incoming edges:
\begin{equation}
\sphi([h_1,\ldots,h_m])=\sum_{j=1}^m\phi_j(h_j),\qquad
\pphi([h_1,\ldots,h_m])=\prod_{j=1}^m\phi_j(h_j).
\label{eq:grammar}
\end{equation}
The convention is identical at every arity; unary sum and product are equivalent. No additional map is implicit after a reduction. Plain sum/product denote identity-edge reductions. In structural encodings, $R=\operatorname{sum}(X)$ denotes one raw affine-route slot, materialized as
\begin{equation}
z_e(x)=a_e^\top\widetilde x+b_e,\qquad a_e\in\R^d,
\label{eq:route}
\end{equation}
where $\widetilde x$ is standardized using training statistics. Repeated $R$ symbols mean independent affine projections, not one shared scalar. For example,
\begin{equation}
B=\sphi([R,\pphi([R,R])])
\quad\Longrightarrow\quad
h_B(x)=\phi_1(z_1(x))+\phi_2\!\left(\phi_3(z_2(x))\phi_4(z_3(x))\right).
\label{eq:example-neural}
\end{equation}
Our models explicitly add $\phi_{\rm out}(h_B(x))$, equivalently a unary sum wrapper, giving five maps in this example. This output map is counted, not hidden in Eq.~\eqref{eq:grammar}.

A constructor maps source equations $\mathcal S$ to a bank $\C=\{B_1,\ldots,B_K\}$. Construction uses no held-out formula, samples, evaluations or distribution; the bank is frozen before target fitting. Each builder materializes at the target input dimension, its continuous parameters are fitted from training data, and validation selects one model. Formula-based structural auditing is a separate evaluation, not model selection. Freezing the bank makes source-side discovery reusable; fitting affine input routes avoids requiring named source variables to correspond to named target variables. Bank size $K$ is configurable.

\paragraph{Unary maps and optional annotations}
One numerical realization is
\begin{equation}
\phi(z)=az+b+\sum_{g=1}^{G_\phi}c_g k(z;\eta_g).
\label{eq:kernel-map}
\end{equation}
The kernel is an interchangeable implementation choice, not the structural contribution. Geometry $\eta_g$ is frozen in the reported experiments; affine bases and coefficients are learned. The analyser may supply optional source-side unary-complexity annotations $c_\phi$. These do not define a basis size: a separate numerical policy may use or ignore them without changing the skeleton. The experimental policy and geometry calibration are specified in Section~\ref{sec:realization-settings} and Appendix~\ref{app:complexity}.

\paragraph{Source-role materialization}
\label{sec:default-materialization}
An envelope has node cores $c_v$, a builder-wide reserve $S_B$, and source-derived role/prior metadata. At dimension $d$, node $v$ receives $\min(d,c_v)$ core routes and $S_B$ reserve occurrences, each with independent affine parameters. Core indices start at zero; reserve indices start after the largest materialized core and recur across destinations. For raw occurrence $e$, let $\rho_e$ be its role identifier and $\pi_e$ its initial unary affine-base prior. The map group is
\begin{equation}
g(e)=(\rho_e,G_e,\pi_e).
\label{eq:map-group}
\end{equation}
Occurrences in a group share the complete unary function but retain independent input projections. Different component budgets or priors split groups. Intermediate and output maps are always distinct. Sharing stays within one candidate and seed, never across targets. Finite representatives lacking source-role identifiers use distinct maps on every edge. Roles describe aligned source positions, not target variable identities. Thus shared functions can be evaluated at different learned inputs, and sharing need not equate activations. This design reduces independent unary parameters while preserving each occurrence's freedom to choose and rescale its input. Keeping intermediate and output maps distinct avoids imposing source-role ties on transformations of already-composed quantities.

Let $R_B$ count all raw affine occurrences and $\mathcal G_B$ all distinct maps, including intermediate/output maps. The unique trainable-parameter count is
\begin{equation}
P(B,d)=(d+1)R_B+\sum_{g\in\mathcal G_B}(G_g+2).
\label{eq:params}
\end{equation}
Affine occurrences count individually; map parameters count once per group. Frozen normalization and geometry are not trainable. Bottom-up evaluation follows Eq.~\eqref{eq:grammar}, applies the explicit output map, and returns predictions to physical units without an additional learned output affine.

\subsection{Grammar quality: mismatch, unused capacity and coverage}
\label{sec:metrics}
For target node $v$ and builder node $w$, write $o$ for sum/product type, $r$ for raw-route count, and $a$ for total arity. A partial alignment $A$ is root-matched, one-to-one and parent-preserving. In the finite private-route case,
\begin{equation}
\begin{aligned}
M(A)&=\sum_{v\text{ unmatched}}(1+r_v)+\sum_{(v,w)\in A}
 \left[\mathbf1\{o_v\ne o_w,\ a_v\ne1\}+(r_v-r_w)_+\right],\\
U(A)&=\sum_{w\text{ unmatched}}(1+r_w)+\sum_{(v,w)\in A}(r_w-r_v)_+.
\end{aligned}
\label{eq:mu}
\end{equation}
Missing nodes/routes and nonunary operator disagreements incur mismatch $M$; extra builder nodes/routes incur unused capacity $U$. Recursively matching child subtrees is a linear assignment with dummy missing/unused subtrees, solvable by nested Hungarian matching \citep{kuhn1955hungarian}. The common evaluator uses the equivalent integral parent-constrained formulation, minimizing $M+U$, then $M$ and deterministic ties. All targets, including uncovered ones, enter the means.

\paragraph{Reserve accounting}
\label{sec:reserve-metric}
For KS-IES, use dimension-capped cores in Eq.~\eqref{eq:mu} to obtain $M_0,U_0$. A joint alignment/reserve allocation allows
\begin{equation}
M=M_0-s,\quad U=U_0+S_B-s,\qquad
0\leq s\leq\min\!\left(S_B,\sum_{(v,w)\in A}(r_v-r_w)_+\right),\quad s\in\mathbb Z.
\label{eq:reserve-score}
\end{equation}
This scores reserve units \emph{globally once}. Neural materialization instead offers the reserve indices at \emph{each node}, producing $N(B)S_B$ independent affine occurrences. There is no neural gate enforcing one destination per reserve unit. Consequently, $U$ measures unused abstract envelope capacity, not inactive parameters or physical edges. Parameter and operation counts use the expanded realization. The global reserve convention is conservative about reserve use, but zero mismatch is not an exact-representation certificate for finite, tied kernels.

Coverage is a separate existential quantity:
\begin{equation}
\operatorname{Coverage}(\C,\mathcal T)=\frac{100}{|\mathcal T|}\sum_{q\in\mathcal T}
\mathbf1\{\min_{B\in\C,A,s}M(q,B;A,s)=0\}.
\label{eq:coverage}
\end{equation}
It is not the fraction for which the $M+U$ winner or validation winner has zero mismatch. A two-route product matched to a three-route product has $(M,U)=(0,1)$; matched to a two-route sum, it has $(1,0)$. Equal $M+U$ does not imply equal coverage. Size reports count interaction nodes and all unary-map occurrences, including output maps, separately from distinct maps and selected model parameters.

\subsection{Alternative source-side constructors within the framework}
\label{sec:constructors}
Only declared inputs are variables. Noninput symbols and compound constant-only expressions consume no raw routes; unresolved constant values are not silently invented for data generation. Normalized source addition and multiplication obey associativity and commutativity, removing differences due solely to operand order or identity-connected grouping. These rewrites do not permit collapsing arbitrary learned maps between nodes. The three alternatives below first process normalized \emph{original-expression} trees, retaining named unary operations and constant labels, and project to generic $\phi$ only after finite representative selection. This preserves each published method's native structural input. Finite source representatives supply executable arithmetic trees without assigning invented semantics to a soft graph or an open symbolic pattern.

\paragraph{FGW graph clustering}
\label{sec:fgw-constructor}
Following \citet{vayer2019optimal}, AST graphs use undirected shortest-path distances, uniform masses and categorical features whose unequal-label squared distance is one. POT's unregularized squared-loss FGW solver \citep{flamary2021pot}, with feature/structure weight $\alpha=0.5$, alternates assignments and barycenter updates. Each barycenter starts from a source graph and retains that graph's order. Within its cluster, the nearest source expression to the barycenter becomes the finite representative; \emph{that tree}, not the soft barycenter, is projected into the neural grammar.

\paragraph{TED average linkage}
Unit-cost ordered tree edit distances are computed with APTED \citep{pawlik2016tree}. Average-linkage clustering supplies groups, and each group's medoid supplies a finite expression before $\phi$ projection. This is not an unordered AC edit-distance solver.

\paragraph{Budgeted ACUOS$^2$}
The native generalizer of \citet{alpuente2019acuos2} operates within the same TED groups. A verified finite source instance of the retained pattern becomes the representative. Pairs exceeding 30 seconds are skipped, retaining the previously verified pattern; skipped sources remain in the dataset but are not claimed to be generalized. This is an approximate n-way adapter, not complete native enumeration or independent clustering. When distinct representatives collapse under $\phi$ projection, all alternatives increase the native count by the observed shortfall and add distinct outputs without padding. The bank can therefore combine outputs of several native cuts. Appendix~\ref{app:constructors} records the detailed interfaces.

\subsection{KS-inspired Interaction Envelope Synthesis (KS-IES; proposed)}
\label{sec:ies}
KS-IES operates directly on generic-$\phi$ interaction trees. For tree $T$, let $N(T)$ count nodes and define $C(T)=N(T)+\sum_v r_v$. Write $q\preceq B$ when roots match, every source child embeds injectively in a builder child, and matched nodes satisfy $r_v\leq r_w$ and $(o_v=o_w\ \text{or}\ a_v=1)$. Intermediate skipping or node insertion along a matched edge is forbidden. Additional builder children can be neutralized. Define
\begin{equation}
u(q,B)=\min_{A:q\preceq B}\left[\sum_{(v,w)\in A}(r_w-r_v)+
\sum_{w\text{ unmatched}}(1+r_w)\right],
\label{eq:construction-unused}
\end{equation}
and set $u=+\infty$ if embedding fails. Identical source trees form classes $(q_i,w_i)$ weighted by equation frequency. For cluster $I$ with envelope $B$,
\begin{equation}
J(I,B)=\sum_{i\in I}w_i u(q_i,B),\qquad
\mathcal J(\C)=\sum_i w_i\min_{B\in\C}u(q_i,B).
\label{eq:ies-cluster-objective}
\end{equation}
Thus construction minimizes unused envelope capacity \emph{subject to source embedding}; it does not optimize the unconstrained $M+U$ target-reporting criterion. The constraint keeps accepted merges from discarding assigned source interactions, while the objective prefers smaller common envelopes among feasible choices. Frequency weighting retains equation prevalence after deduplication rather than giving a rare class the same total influence as a frequent one. This is a structural synthesis objective, not an assumed predictor of neural error.

To propose $H=\operatorname{Merge}(A,D)$, roots must share an operator or one must be unary. Retain the nonunary operator, take the maximum root raw count, and recursively pair children by augmented linear assignment. A feasible child pair has cost
\begin{equation}
\delta(A',D')=u(A',H')+u(D',H')-C(A')-C(D'),\qquad H'=\operatorname{Merge}(A',D').
\label{eq:merge-delta}
\end{equation}
Dummy matches cost zero and retain the unmatched subtree. A proposal is eligible only if both envelopes and all associated source classes embed. Greedy merging selects the smallest increase in $J$. Exact ties use source-dimension dispersion, size, signatures and stable indices as specified in Appendix~\ref{app:ies-ties}; no target statistic is used.

\begin{algorithm}[t]
\caption{Source-only KS-IES synthesis. The complete tie rules and allocation equations are in Appendices~\ref{app:allocation}--\ref{app:ies-ties}.}
\label{alg:ksies}
\begin{enumerate}[leftmargin=*]
\item \textbf{Input:} ordered sources $\mathcal S$, bank size $K$, refinement limit $T$, core/reserve quantiles $q_c,q_r$ (experimental values in Section~\ref{sec:hyperparameters}).
\item Remove constant-only inputs; collapse maximal unary computations; flatten same-operator reductions only across identity links. Canonicalize and form frequency-weighted classes. Require at least $K$ distinct classes.
\item Initialize one envelope per class. Repeatedly take the eligible minimum-$\Delta J$ merge until $K$ remain; fail explicitly if no eligible merge exists.
\item Freeze a proposal pool of original classes and final greedy envelopes. At most $T$ times, enumerate selected/unselected one-for-one swaps; accept the best only if every source remains embeddable and $\mathcal J$ improves by more than the numerical acceptance tolerance.
\item Order the bank, assign each source to a minimum-$u$ feasible envelope, and reconstruct actual raw-port demands on raw-site alignments. Compute node cores, reserve deficits and independent-prefix/edge priors from sources only.
\item Freeze the bank and audit capacity feasibility after allocation. Optional unary-complexity annotation is a separate pass. No neural fitting or target information enters synthesis.
\end{enumerate}
\end{algorithm}

\paragraph{From source incidence to neural capacity}
Assigned-source alignments and all-compatible-source alignments are distinct populations. For incidence only, positive raw counts are projected to one site while actual port counts $n_{qv}$ remain annotations. The global $q_c$ quantile of visited assigned-node demands supplies a raw-site floor. Node core $c_v$ is the larger of that floor and its maximum assigned demand. After capping cores by the source dimension, each compatible source contributes its \emph{total} remaining raw deficit; its builder's $q_r$ quantile gives $S_B$. Cores retain assigned-source demand, whereas reserves provide extra capacity suggested by compatible sources beyond that assignment. Per-node median assigned demands determine initially active core prefixes; other core/reserve maps start neutral, and intermediate edges use assigned-source majority priors. These priors avoid initializing every optional branch as active, but remain trainable rather than enforcing frozen gates. Exact populations and allocation equations are given in Appendix~\ref{app:allocation}.

\paragraph{Worked example and coverage boundary}
In the Physics + Dynamics/Mathematics + Biology/Chemistry source fold, II.24.17 is $y=\sqrt{\omega^2/c^2-\pi^2/d^2}$, where $c,d,\omega$ are inputs and $\pi$ is constant. It projects to $B_9=\sphi([R,\pphi([R,R])])$ with the square root on the explicit output map. Its 17 assigned sources require root/child raw counts $(1,2)$. The fold-wide floor is three, giving cores $(3,3)$; 159 compatible sources give reserve $S_{B_9}=1$. At $d=3$, the source has $(M,U)=(0,4)$, while the network has eight affine occurrences and ten map occurrences. With uniform $G=3$ only for illustration, nine distinct maps give $P=77$. This distinguishes a source skeleton, allocated envelope and tied finite model.

Merging and swaps preserve source embeddings, but final dimension caps and quantile reserves need not. We therefore audit source incidence again after allocation and recompute held-out coverage on final capacities. Neither certificate guarantees numerical fitting accuracy.

\subsection{Benchmarks and source--target splits}
\label{sec:setup}
\label{sec:benchmarks}
\paragraph{Four three-to-one transfers}
Domain300 contains 75 equations per domain: Physics (Feynman), Dynamics/Mathematics (dynamical-system components and named mathematical expressions), Biology/Chemistry (BioModels reaction expressions with executable source protocols), and the Symbolic regression domain (VSR-DPG modified Livermore2) \citep{jiang2024vertical}. The latter uses positive log-uniform input sampling from the released collection. This is a curated evaluation, not an unmodified standard benchmark. Each approved pool must contain more than 75 eligible unique multidimensional equations before selection, with at most one case per source model and equivalence class. Selected inputs number 2--10. Constant handling and affine equivalence precede the global non-affine unary count; the source-only policy preserves unary complexity strata and limits unusually complex cases. It never ranks candidates by neural error, coverage or transfer results. Supports undergo empirical range audits, not continuous-domain nonsingularity proofs.

The Dynamics/Mathematics panel contains 65 expressions from \texttt{dysts} \citep{gilpin2021chaos}: 55 continuous-system components and ten discrete-map components. Ten further expressions come from the Equation Recovery Benchmark: six from its Strogatz collection and four from its named mathematical Eponymous collection.\footnote{\url{https://huggingface.co/datasets/EquationDiscovery/Equation_Recovery_Benchmark}} Under the joint multidimensionality, affine/permutation-uniqueness and one-equation-per-source requirements, \texttt{dysts} alone could not supply a 75-equation panel. The supplementary collections expanded the candidate pool sufficiently to construct the panel; all candidates then underwent the same quality audit and complexity-balanced selection. The final 65/10 split is the resulting allocation, not a prescribed source quota.

In each fold, the other three domains (225 equations) construct a frozen bank; all 75 held-out equations receive structural evaluation. Numerical evaluation selects four distinct equations nearest each domain's 10th, 30th, 50th, 70th and 90th percentiles of global non-affine unary count, using minimum-cost assignment and fixed SHA-256 ties. Counts include input, intermediate and output functions. This yields 20 targets per domain, 80 total. Source/target class overlap is audited under the declared equivalence relation. The same bank serves all 20 targets in its held-out domain.

\paragraph{PDE-10}
\label{sec:pde}
This separate application constructs each bank from all 300 source equations, not from PDE solutions. The ten problems are advection, Burgers, Fisher--KPP, anisotropic heat, variable-coefficient heat, wave, Laplace, Helmholtz, Allen--Cahn and KdV. Appendix~\ref{app:pde} defines their equations, domains, exact solutions and boundary/initial data. Training uses residuals and prescribed constraints; exact interior solution values are used only for validation and test. For every seed, use 10,000 uniform interior collocation points, 2,000 boundary points, 2,000 initial points when applicable and 2,000 derivative-condition points for wave/KdV. Independent validation and test sets each have 10,000 interior points. The loss is
\begin{equation}
\mathcal L_{\rm PDE}=\frac{0.01}{s_u^2}\operatorname{mean}|\mathcal R[u_\theta]|^2
+\frac{1}{s_u^2}\sum_j\operatorname{mean}_{D_j}|\mathcal B_j u_\theta-g_j|^2.
\label{eq:pde-loss}
\end{equation}
Here $D_j$ are value/derivative constraint sets and $s_u$ comes only from prescribed boundary/initial values, not interior solutions. Derivatives are computed in physical coordinates after inverse normalization. Using exact interior validation values to choose an architecture is an analytic-solution-assisted protocol, not a reference-free PDE solver.

\subsection{Experimental questions and evaluation protocol}
\label{sec:reporting-matrix}
The experiments address three distinct questions, with a common target cohort, candidate budget and declared fitting protocol within each benchmark. Outcomes do not enter these comparison definitions.

\paragraph{Does the framework depend on the proposed constructor?}
Replace KS-IES with FGW, TED or ACUOS$^2$, while retaining source-only construction, projection into the common neural grammar and target-side fitting and selection. This comparison is intended to test applicability beyond our constructor and to compare alternative ways of obtaining transferable structures. It is not a test against three unrelated neural baselines.

\paragraph{Does source-equation analysis add value beyond a predefined sparse family?}
Replace the equation-derived bank with three hand-designed sparse families: SMPF-inspired, SOPNN-inspired and LRNN-inspired. These controls retain learnable unary functions and explicit composition but remove the use of source equations to design the architecture bank. The question is whether analysing other fields provides a useful prior beyond choosing generic sparse arithmetic patterns. Their differing routing and basis policies are specified explicitly; the study compares complete designs rather than asserting a topology-only intervention.

\paragraph{How does equation-derived organization compare with standard neural architectures?}
Compare with MultKAN, MLP and Fourier-MFN to assess predictive accuracy and model size. MultKAN is the closest layered reference because it also learns unary edge functions and includes multiplication; its layout is not synthesized from the source equations. MLP and Fourier-MFN test broader neural alternatives. These comparisons are intended to assess the practical accuracy--size tradeoff, not to establish impossibility for a dense architecture.

Each numerical comparison allocates 18 candidates and ten seeds per equation. Main models, constructor options and SMPF are evaluated on Transfer-80 and PDE-10; SOPNN-inspired and LRNN-inspired results are reported for Transfer-80. Aggregation requires all candidates and seeds for the same equations in both compared methods.

\paragraph{Selection and errors}
Original-scale MSE is divided by the evaluated split's population target variance to give NMSE. The training variance used for standardization is not substituted into that reporting denominator. A single candidate is chosen per equation by mean log validation NMSE across ten seeds; we do not choose ten different builders. For $n$ completed equations,
\begin{equation}
\widehat B_q=\arg\min_B\frac1{10}\sum_{s=421}^{430}\log\nmse_{q,s}^{\rm val}(B),\qquad
\gnmse=\exp\!\left[\frac1{10n}\sum_{q,s}\log\nmse_{q,s}^{\rm test}(\widehat B_q)\right].
\label{eq:gnmse}
\end{equation}
All selected errors are positive and finite; no reporting floor or clipping is applied. GMSE analogously uses original-scale MSE. Threshold percentages classify the ten-seed equation-level geometric mean, without replacing the error. Shared trainable tensors are counted once; dense models count all trainable parameters, not only active connections. Raw sampling fingerprints, configuration identities and candidate completeness are checked before aggregation.

Validation selects a single reusable architecture choice for each equation across its restarts, while the independent test split measures prediction error. Normalization makes errors comparable across differently scaled responses; geometric averaging gives equations equal weight in log error. An equation-level win, loss or tie means strictly lower, higher or exactly equal ten-seed test GNMSE, respectively. These are descriptive comparisons. Parameter accounting separates the independently fitted model size from the cost of evaluating and training all candidates.

\subsection{Experimental configuration and hyperparameters}
\label{sec:hyperparameters}
The following values specify the reported experiments; they are configurable choices rather than theoretical requirements or claims of optimality. Method definitions above do not depend on their particular values.

\paragraph{Constructor settings}
All banks use $K=18$, matching the candidate count of the numerical sweeps. KS-IES uses $T=6$ refinement rounds, improvement tolerance $10^{-9}$, core quantile $q_c=0.85$ and reserve quantile $q_r=0.95$. FGW uses feature/structure weight 0.5; the ACUOS$^2$ adapter uses a 30-second pair budget. Deterministic tie-breaking, quantile interpolation and native-count adjustment are specified in Appendices~\ref{app:constructors}--\ref{app:ies-ties}.

\paragraph{Sampling and optimization}
\label{sec:fit-budget}
For every transfer equation and seed 421--430, generate independent 10,000-point training, validation and test sets: 30 sampling sets and 300,000 observations per equation. Candidate models and methods share samples within an equation/seed. Source-native box, trajectory or SBML/SED-ML supports are used; trajectory tests are pointwise regression, not forecasting or transfer to new initial conditions. Input/target standardization uses training means and population standard deviations only, avoiding validation/test information in scaling. Full-data float64 seed-batched L-BFGS makes 50 outer calls with at most 20 inner iterations, history size 100 and independent strong-Wolfe line searches. Full-batch quasi-Newton fitting is suited to these compact smooth models; the common maximum budget controls optimization effort without assuming convergence. Seed batching shares neither parameters nor optimizer histories.

\paragraph{Numerical realization}
\label{sec:realization-settings}
The experimental kernel is $k(z;\mu_g,\sigma)=\exp[-\tfrac12((z-\mu_g)/\sigma)^2]$. Component budgets round optional source annotations to $\{3,9,15\}$; geometry is calibrated once on training activations and frozen. Appendices~\ref{app:complexity}--\ref{app:realization} specify rounding, centers, widths and seeded initialization. Gaussian kernels are an implementation choice, not a required component of the framework.

\paragraph{Neural baselines}
MLP crosses depths $\{1,2,4\}$, widths $\{32,64,128\}$ and $\{\tanh,\mathrm{SiLU}\}$. Fourier-MFN crosses the same depths/widths and frequency scales $\{1,4\}$. MultKAN uses $q=\lceil d/2\rceil$, first hidden widths $\{[q,0],[q,1],[q+1,1]\}$, second hidden widths $\{\mathrm{None},[2,0],[0,1]\}$ and spline grids $G\in\{10,30\}$, with binary products. Its cubic spline grids remain fixed; node affines and the disabled symbolic branch are frozen. This is the declared compact fixed-grid protocol, not the original KAN paper's adaptive tuning, and no separate original-KAN result is claimed. Full architecture conventions and the preliminary grid-refinement failure are documented in Appendix~\ref{app:baselines}.

\paragraph{Structure-family replacement}
The SMPF-inspired replacement uses coordinate-connected hidden sums and an outer sum of unary maps, following the compositional form in \citet{abroshan2023symbolic}, but no target-specific primitive or structure search. Its 18 candidates cross hidden width $\{2,4,8\}$, connectivity fraction $\{1/3,2/3,1\}$ and $G\in\{10,30\}$. There are no learned cross-coordinate input projections. This is a neural structure-family ablation, not the published primitive-search pipeline.

\paragraph{Replacing source discovery}
The SOPNN-inspired bank adapts the sum-of-products family of \citet{lin2000sopnn}; the LRNN-inspired bank adapts the learnable product-structured family of \citet{maharaj2026product}. Both use private $G=15$ maps at every interaction, including a nonlinear map on each product branch before summation. These are structure-family adaptations, not reproductions of either paper's native model or training. The same integer grids serve all four domains; only input dimension enters materialization. Appendix~\ref{app:discovery-controls} specifies the grids, equations, parameter counts and sampling audit. Both controls use the recorded sample sizes, seed IDs, standardization and optimizer settings above. Exact sample-array identity with the KS-IES run is not certified because its per-array receipts are unavailable for this comparison.

\paragraph{Reproduction}
One complete transfer method uses $80\times18\times10=14{,}400$ fits; one PDE method uses 1,800. Appendix~\ref{app:launch} gives commands to reconstruct banks, validate configurations, train, resume and regenerate unfloored tables. Frozen sources and results are hash-identified. This paper reports source construction separately from all target candidate fitting and from selected-model forward cost.

\FloatBarrier
\section{Results}
\label{sec:numerical-results}
\subsection{Cross-domain transfer}
Every method in Table~\ref{tab:proposed-interim} completes all 18 candidates and ten seeds on the same 80 tasks: 20 equations in each held-out domain.

\begin{table}[htbp]
\centering
\caption{Transfer-80 main benchmark. Errors are unfloored test GNMSE; parameters and forward arithmetic FLOPs are means of validation-selected models. Nonlinear evaluations are reported separately in Appendix~\ref{app:forward-ops}.}
\label{tab:proposed-interim}\label{tab:main-forward-ops}
\begin{tabular}{@{}lrrr@{}}\toprule
Model & Test GNMSE & Parameters & Arithmetic FLOPs\\\midrule
KS-IES (default) & $9.949\times10^{-9}$ & 205.01 & 1,077.33\\
MLP & $2.157\times10^{-7}$ & 28,013.80 & 55,356.00\\
Fourier-MFN & $4.883\times10^{-7}$ & 31,543.00 & 62,056.40\\
MultKAN & $9.058\times10^{-5}$ & 386.19 & 1,566.76\\\bottomrule
\end{tabular}
\end{table}

KS-IES has 21.68 times lower aggregate GNMSE and 136.64 times fewer mean selected parameters than MLP. Its equation-level wins/losses/ties are 42/38/0. The largest log-error difference is on Dynamics/Mathematics, while MLP has lower aggregate error on Symbolic regression (Table~\ref{tab:main-domains}).

\begin{table}[htbp]
\centering
\caption{Test GNMSE by held-out domain, with 20 identical completed equations in every row. Each skeleton bank is constructed from the other three domains.}
\label{tab:main-domains}
\setlength{\tabcolsep}{5pt}
\begin{tabular}{@{}lrrrrr@{}}\toprule
Held-out domain & $n$ & KS-IES & MLP & Fourier-MFN & MultKAN\\\midrule
\inputtable{generated/numerical_final_1789128582/main_domain_rows.tex}
\bottomrule\end{tabular}
\end{table}

The accuracy profiles cross: 40.0\% of KS-IES equations are below $10^{-8}$ and 78.8\% below $10^{-4}$, versus 27.5\% and 87.5\% for MLP. KS-IES reaches below $10^{-10}$ on 19/80 equations. Appendix~\ref{app:accuracy-profile} reports all six thresholds and original-scale error comparisons.

\paragraph{Forward computation}
The selected KS-IES models use 51.38 times fewer arithmetic operations than MLP and 57.60 times fewer than Fourier-MFN. KS-IES uses 143.89 exponentials per sample, whereas optimized MultKAN uses 8.36 SiLU and 8.36 floor evaluations. Appendix~\ref{app:forward-ops} gives the complete operation counts.

\subsection{PDE solving}
\label{sec:pde-results}
Every model in Table~\ref{tab:main-pde-cases} completes all 18 candidates and ten seeds on all ten PDE problems, giving 1,800 fits per model.

\begin{table}[htbp]
\centering
\setlength{\tabcolsep}{3pt}
\caption{PDE-10 test GNMSE after residual/constraint training. Every entry uses a complete 18-candidate, ten-seed sweep. Reference solutions define validation/test errors, not interior training labels.}
\label{tab:main-pde-cases}
\begin{tabular}{@{}lrrrr@{}}\toprule
PDE problem & KS-IES & MLP & Fourier-MFN & MultKAN\\\midrule
\inputtable{generated/numerical_final_1789128582/pde_main_case_rows.tex}
\bottomrule\end{tabular}
\end{table}

\begin{table}[htbp]
\centering
\caption{Complete matched PDE-10 aggregates. Parameters are means of validation-selected models.}
\label{tab:main-pde}
\begin{tabular}{@{}lrr@{}}\toprule
Model & Test GNMSE & Parameters\\\midrule
\inputtable{generated/numerical_final_1789128582/pde_complete_rows.tex}
\bottomrule
\end{tabular}
\end{table}

On all ten problems, KS-IES records 9 wins, 1 loss and 0 ties against MLP, with 37.40 times lower aggregate error and 139.18 times fewer mean parameters. Six KS-IES problems reach below $10^{-8}$.

\subsection{Skeleton quality on all held-out equations}
\label{sec:mechanistic}
\label{sec:structural-results}
On all 300 held-out equations, KS-IES covers 265/300; FGW, TED and ACUOS$^2$ cover 171, 184 and 197 (Table~\ref{tab:struct}). Source incidence feasibility is 225/225 before KS-IES capacity allocation in every fold and 225/225, 224/225, 225/225, 224/225 afterward, in Physics, Dynamics/Mathematics, Biology/Chemistry and Symbolic regression fold order.

\begin{table}[htbp]
\centering
\caption{Aggregate skeleton quality across the four folds ($K=18$). Coverage is existential; mean mismatch/unused use $M+U$ matching over every target. Edges are expanded unary-map occurrences, not shared parameter groups. Full per-domain panels and distinct-map counts appear in Appendix~\ref{app:structural-panels}.}
\label{tab:struct}
\begin{tabular}{@{}lrrrrrr@{}}\toprule
Constructor & Coverage \% & Mismatch & Unused & Mismatch+unused & Nodes & Edges\\\midrule
KS-IES &88.33&1.103&2.060&3.163&4.06&19.31\\
FGW &57.00&1.290&0.390&1.680&2.72&7.97\\
TED &61.33&1.633&0.510&2.143&3.78&10.62\\
ACUOS$^2$ &65.67&1.293&0.600&1.893&3.83&10.75\\\bottomrule
\end{tabular}
\end{table}

\subsection{Alternative equation-derived constructors}
\label{sec:constructor-study}\label{sec:mechanistic-protocol}
Table~\ref{tab:constructor-numerical} reports the four constructor options within Skeleton-KAN on both completed benchmarks.

\begin{table}[htbp]
\centering
\caption{Equation-derived constructor options within Skeleton-KAN. All entries use complete 18-candidate, ten-seed sweeps.}
\label{tab:constructor-numerical}
\begin{tabular}{@{}lrrrr@{}}\toprule
&\multicolumn{2}{c}{Transfer-80}&\multicolumn{2}{c}{PDE-10}\\
\cmidrule(lr){2-3}\cmidrule(l){4-5}
Structure choice & Test GNMSE & Parameters & Test GNMSE & Parameters\\\midrule
KS-IES (default)&$9.949\times10^{-9}$&205.01&$1.530\times10^{-8}$&109.40\\
FGW&$3.182\times10^{-8}$&108.70&$6.059\times10^{-9}$&84.70\\
TED&$5.429\times10^{-8}$&144.69&$1.522\times10^{-8}$&117.60\\
ACUOS$^2$&$4.442\times10^{-8}$&145.59&$1.669\times10^{-8}$&96.80\\\bottomrule
\end{tabular}
\end{table}

KS-IES has 3.20 times lower Transfer GNMSE than FGW, with 1.89 times its parameters; FGW has 2.52 times lower PDE GNMSE with fewer parameters. On Biology/Chemistry, TED has 2.19 times lower GNMSE than KS-IES. All three alternative constructors have lower aggregate Transfer error and smaller mean selected models than the declared MLP sweep. TED and ACUOS$^2$ share 17/18 and 18/18 topology-plus-budget realizations in Physics and Symbolic regression, respectively.

\subsection{Source-derived versus hand-designed sparse structures}
\label{sec:discovery-replacement}
All three hand-designed sparse families complete all $80\times18\times10=14{,}400$ transfer fits. Table~\ref{tab:discovery-replacement} reports their validation-selected results; the SMPF-inspired control also completes PDE-10.

\begin{table}[htbp]
\centering
\caption{Source-derived KS-IES versus three hand-designed sparse structure families. Each bank offers 18 candidates and ten seeds. Errors are unfloored test GNMSE; parameters are means of selected models. Dashes denote results not reported. These controls adapt structure families, not complete native-paper pipelines.}
\label{tab:discovery-replacement}\label{tab:smpf-study}
\begin{tabular}{@{}lrrrr@{}}\toprule
&\multicolumn{2}{c}{Transfer-80}&\multicolumn{2}{c}{PDE-10}\\
\cmidrule(lr){2-3}\cmidrule(l){4-5}
Architecture bank & GNMSE & Parameters & GNMSE & Parameters\\\midrule
KS-IES & $9.949\times10^{-9}$ & 205.01 & $1.530\times10^{-8}$ & 109.40\\
LRNN-inspired & $1.484\times10^{-7}$ & 204.40 & --- & ---\\
SMPF-inspired & $3.897\times10^{-7}$ & 637.65 & $1.142\times10^{-6}$ & 420.00\\
SOPNN-inspired & $1.129\times10^{-5}$ & 485.86 & --- & ---\\\bottomrule
\end{tabular}
\end{table}

KS-IES has 14.91 times lower unfloored aggregate error than the LRNN-inspired control, with mean selected parameter counts of 205.01 and 204.40. It records 51 wins and 29 losses against LRNN-inspired, and 76 wins and 4 losses against SOPNN-inspired, with no ties. KS-IES has 39.17 times lower Transfer GNMSE than the SMPF-inspired control, while SMPF has slightly lower GNMSE on Symbolic regression. Per-domain and per-PDE records are retained in Appendix~\ref{app:extended-results}.

The LRNN-inspired control has lower GNMSE on Physics ($6.918\times10^{-7}$ versus $8.533\times10^{-7}$) and on Physics plus Symbolic regression combined ($6.442\times10^{-6}$ versus $6.856\times10^{-6}$). The largest log-error separation is in Dynamics/Mathematics. Appendix~\ref{app:discovery-results} reports all four domains and a $10^{-10}$ sensitivity floor, under which the LRNN-inspired/KS-IES aggregate error ratio is 1.34.

\FloatBarrier
\section{Discussion}
\label{sec:discussion}
\paragraph{What transfers} Source-derived interactions support compact approximators, not a universal vocabulary of scientific laws. Source-isolated construction also differs from prospective confirmation on untouched domains: this evaluation is exploratory.

\paragraph{Framework scope and constructor quality} The three alternative source-derived constructors test the framework beyond KS-IES. Their aggregate accuracy and compactness show that useful cross-domain architectural priors are not confined to our synthesis algorithm. Within this framework, KS-IES gives the lowest aggregate Transfer error, supporting its more direct alignment with the neural composition grammar on that benchmark. FGW is stronger on PDE-10, so this is not a universal constructor ranking. The substantial overlap between TED and ACUOS$^2$ banks also limits their independence as evidence.

\paragraph{Why analyse equations rather than specify a sparse family?} The three hand-designed sparse controls retain learned unary maps and explicit composition while removing equation-derived structural discovery. Their comparison addresses a different question from dense-network comparisons: whether generic arithmetic sparsity alone supplies an equally useful prior. KS-IES improves aggregate error over all three, including the LRNN-inspired bank at nearly equal mean selected parameter count. This supports analysing equations from other fields as a practical source of useful organization beyond these hand-designed families. It does not establish that manual design cannot match a particular target: the LRNN-inspired bank is stronger on Physics. Sharing, basis allocation, priors and execution layout also differ, so the measured contribution is that of the source-derived design pipeline, not clustering in isolation.

\paragraph{What the dense comparison adds} MultKAN tests whether a generic layered network with learned unary functions provides the same accuracy--size behavior as an equation-informed sparse organization. Its result supports the value of deliberate interaction design under the declared training protocol; it does not mean dense KAN is a careless design or incapable of fitting the targets. MLP and Fourier-MFN provide broader neural references. Together, the comparisons form a progression from grammar-aligned synthesis, through adapted source-structure methods and predefined sparse families, to generic dense layouts. The observed Transfer ordering is not an expressivity theorem: MLP lies within the range of the sparse controls, and rankings change by domain.

\paragraph{Interpretability and capacity} Affine mixing, cancellation and equivalent parameterizations prevent unique physical interpretations; neither exact recovery nor the generating dependency graph is claimed. Coverage does not guarantee finite-kernel approximation, and train--test agreement does not isolate the optimization gap in Eq.~\eqref{eq:optimization-gap}. An $Ax+b$ input bottleneck makes a model constant along $\ker A$; target exclusion depends on effective directions, not simply variable count.

Structural coverage is not an accuracy ranking. Finite kernels, affine mixtures, sharing and optimization separate a learned model from literal tree alignment. An embedding can exist without a successful finite-budget fit, and a learned composition can approximate a target without a certified embedding. Post-hoc associations in Appendix~\ref{sec:audits} therefore do not establish causal benefits of adding nodes. Likewise, PDE residual supervision supplies information absent from ordinary value regression, so the difference between the two applications cannot be attributed to architecture alone.

\paragraph{Comparison boundaries} Wins/losses/ties are descriptive, not significance tests. Geometric means are sensitive to near-roundoff residuals, which do not establish exact recovery. The discovery-replacement floor sensitivity shows that these residuals materially affect aggregate effect size; domain tables and cumulative profiles are therefore important complements. Declared baseline sweeps are not size lower bounds. MultKAN uses fixed grids, so its result does not establish a limitation of adaptively tuned KANs. Constructor and SMPF comparisons include realization differences. Exact-reference PDE validation and pointwise trajectory regression do not test unseen physical regimes. Forward-operation savings exclude synthesis and all-candidate training and do not establish wall-clock latency rankings.

\paragraph{Next evidence} Priorities are fresh domains, uncertainty, convergence and complete compute accounting. Source-frozen $18\to15\to12\to9$ restrictions can reuse fits but differ from rebuilding each bank. Appendix~\ref{sec:future-skeleton-layers} defines an untested multi-output extension; no layer results are claimed.

\section{Conclusion}
\label{sec:conclusion}
Structures extracted from other scientific domains can form useful reusable architectural priors for compact learned approximators. The framework separates source-side structural synthesis, optional metadata and target-side unary fitting. KS-IES and three adapted constructors demonstrate compact models with low aggregate error on matched transfer and PDE benchmarks. Domain-dependent rankings and structural/numerical disagreement limit this finding: reusable sparse computation, not exact scientific-law recovery.

\FloatBarrier
\label{main:lastpage}
\section*{Funding}
This research received no external funding.

\section*{Declaration of competing interest}
The author declares no competing interests.

\section*{Data and code availability}
The accompanying reproduction package contains source equation definitions,
frozen skeleton banks, training configurations, executable code and per-seed
numerical results for the reported experiments. Third-party dependencies are
restored during setup from pinned sources with integrity checks. Reproduction
commands are given in Appendix~\ref{app:launch}.

\begingroup
\raggedright
\bibliographystyle{unsrtnat}
\bibliography{references}
\endgroup
\clearpage
\appendix
\renewcommand{\thesection}{\Alph{section}}
\section*{Appendices}
\section{Additional context and constructor details}
\label{app:extended-related}
The central distinction is what is reused and when target information enters. Additive and projection-pursuit models specify response families; pruning learns sparsity from the fitted task. KAN and MultKAN learn edge functions in user-specified layered layouts, with additional compilation facilities for known formulas. SMPF and SHAREs search target-conditioned symbolic/compositional models. These are different contributions from freezing equation-derived architecture banks before target samples. Our finite-representative adapters do not claim to replace the published objectives of tree edit distance, FGW or anti-unification.

\subsection{Finite-output constructor interfaces}
\label{app:constructors}
All alternatives retain named unary operations and constant labels during native source processing. Addition and multiplication operands have deterministic canonical order. For FGW, source AST graphs have uniform node mass and undirected shortest-path distance matrices. One-hot features divided by $\sqrt2$ give unit squared distance for unequal labels. The objective is
\begin{equation}
\min_{T\in\Pi(p,q)}(1-\alpha)\sum_{ij}\|F_i-F'_j\|^2T_{ij}
+\alpha\sum_{ii'jj'}|C_{ii'}-C'_{jj'}|^2T_{ij}T_{i'j'},\quad\alpha=0.5.
\end{equation}
POT 0.9.6.post1 supplies the unregularized solver. A barycenter retains its initializing source graph's order. Its cluster's nearest source graph supplies an executable representative; the soft barycenter is not interpreted as a formula. TED caches unit-cost APTED distances and uses average linkage with finite medoids. ACUOS$^2$ operates within those TED groups, retains only verified native generalizers, and skips pairs exceeding 30 seconds. A previously verified pattern is retained on a timeout; skipped members remain in the evaluated dataset, without a claim that the pattern generalizes them. This is a budgeted approximate n-way adapter.

Let $k$ be native cluster count and $b(k)$ the accumulated number of distinct projected skeletons. Begin at $k=K$ and increase by $K-b(k)$ whenever there is a shortfall. Add previously unseen finite outputs from the larger native result, preserving deterministic ordering, until the requested bank is filled. No duplicate padding is allowed. Consequently, the final bank can combine representatives from several cuts; it is not necessarily one native $K$-partition. These decisions use only source records. The alternative pipelines are hybrids using published cores, not unchanged replications of complete published methods.

\section{KS-IES allocation and reproducible execution}
\subsection{Source incidence, quantiles and priors}
\label{app:allocation}
The construction matcher, merge objective and refinement procedure are specified in Section~\ref{sec:ies}. The following allocation equations resolve the two populations summarized by the quantiles. They define the metadata consumed by the neural materializer, not a second target-based construction stage.
\paragraph{Incidence alignment and its two source populations}
After refinement, let $\mathcal A_B$ contain sources assigned to $B$.
For incidence reconstruction only, replace every positive raw count by
one on both sides, recanonicalizing unary operators, and retain the real
ports as annotations. Align these raw-site trees with the embedding
conditions above and the auxiliary alignment tie order in
Appendix~\ref{app:ies-ties}. This is a capacity-separated alignment, not
a claim that several raw ports are one neural input. Let $n_{qv}$ be the
number of real raw ports mapped to builder node $v$; it counts ports
with either identity or non-affine unary maps, not all distinct variables
in the equation. An unvisited builder node has demand zero.
Let $\mathcal H_B$ contain \emph{all} source equations compatible with $B$
under this raw-site matcher, including those assigned to another builder.
The populations $\mathcal A_B$ and $\mathcal H_B$ serve different roles.
The released allocation requires a nonempty assigned population for each
builder; an empty population is a construction failure, not an invented prior.

\paragraph{Core and reserve quantiles}
For integer observations, $Q_p$ sorts the values, linearly interpolates
at index $p(n-1)$ (zero-based), and rounds upward; an empty list gives zero.
The implementation uses $\lceil Q_p^{\rm linear}-10^{-12}\rceil$ to avoid
roundoff above an integer. Pool one observation $n_{qv}$ for each
\emph{visited} node in each assigned-source alignment, including visited
zero-raw nodes but excluding unvisited padding. This pool is weighted by
source occurrences and nodes, not equally by class or builder. Put
\begin{equation}
\begin{aligned}
g&=Q_{0.85}(\{n_{qv}:q\in\mathcal A_B,\ v\text{ visited},\ B\in\mathcal C\}),\\
c_v&=\max\!\left\{\max_{q\in\mathcal A_B}n_{qv},\,
g\,\mathbf1\{v\text{ has a raw site in }B\}\right\}.
\end{aligned}
\label{eq:ies-core}
\end{equation}
The assigned-source maximum is not a quantile trim. The 0.85 term is a
global raw-site floor; it is not a coverage percentage, a target-dimension
quantile, or a percentile of total builder edges. At input dimension $d$,
the core becomes $c_v(d)=\min(d,c_v)$.

For every compatible source, with its own declared dimension $d_q$, compute
\begin{equation}
D(q,B)=\sum_v(n_{qv}-c_v(d_q))_+,
\qquad S_B=Q_{0.95}(\{D(q,B):q\in\mathcal H_B\}).
\label{eq:ies-reserve}
\end{equation}
Thus the reserve quantile summarizes \emph{per-equation total deficits}
after dimension-capping the cores, not separate node-wise deficits.
It is estimated separately for each builder from all compatible sources.

\paragraph{Assigned-source independent-prefix prior}
For each node, take
$h_v=Q_{0.50}(\{n_{qv}:q\in\mathcal A_B\})$, including zero for assigned
sources not visiting that node. Initially activate core role indices
$j<\min(c_v(d),h_v)$ with unary affine base $(1,0)$; initialize the other
core and every reserve occurrence neutrally, as $(0,0)$ at sums or
$(0,1)$ at products. For an intermediate edge, use $(1,0)$ if at least
half of the assigned sources use it (ties active), and the receiving
node's neutral base otherwise. The output map starts with $(1,0)$.
``Independent'' means each node's prefix length and each state edge's
majority are computed separately, rather than copied from one source
incidence pattern. Equal prefix indices at different nodes supply common
role identifiers; they do not identify target variables or tie affine
projections. Section~\ref{sec:default-materialization} specifies the
additional budget/prior compatibility required to share a unary map.
These are initialization priors, not frozen gates.

\subsection{Deterministic KS-IES choices}
\label{app:ies-ties}
This specifies tie-breaking for Algorithm~\ref{alg:ksies}; the primary
objective and capacity formulas remain those in Section~\ref{sec:ies}.
Canonical signatures use compact JSON with sorted dictionary keys,
recursively encoding operator, integer raw count, raw-site flag and
sorted child signatures. Unary operators use the
sum label. First-occurrence source order initializes the classes.
Assignment matrices use this fixed row/column order and SciPy 1.15.3's
linear-assignment routine. A remaining exact matrix tie uses that
routine's returned assignment; no additional random perturbation is added.

For a cluster, define source-dimension dispersion
$D_I=\sum_{q\in I}|d_q-\operatorname{median}_{q'\in I}d_{q'}|$,
where source equations, not just distinct classes, contribute. Eligible
merges are ordered lexicographically by
\begin{equation}
(\Delta J,\ \Delta D,\ J(I\cup I',H),\ N(H)+L(H),\ |I\cup I'|,\
\operatorname{sig}(H),\ i,\ j).
\end{equation}
Here $|I\cup I'|$ counts classes, $(i,j)$ are the current cluster positions,
and $\Delta D=D_{I\cup I'}-D_I-D_{I'}$. The implementation repeats
$\Delta J$ before $\Delta D$, which does not change this order.
Source dimension therefore resolves a primary-score tie even though its
objective coefficient is zero. No target dimension distribution enters it.

An auxiliary embedding cost fixes otherwise ambiguous source assignments.
For an embedding, let $A_+$ and $A_\times$ count maximal unmatched child
branches attached to matched sum and product nodes; let $R_+$ count excess
raw slots, including slots in unmatched subtrees; and let $N_+$ and $L_+$
count unmatched nodes and inter-node edges, including the incoming edge
to an unmatched branch. Define
\begin{equation}
\tau=(A_++2A_\times+R_++N_++L_+,\ N_++L_+,\ A_\times,\ A_+).
\end{equation}
An auxiliary recursive assignment minimizes $\tau$ lexicographically.
It does not replace $u$ in the frequency objective. A source chooses a
feasible builder by $(u,\tau_1,\tau_2,\text{bank position})$.
Refinement uses the current bank positions; after the last swap the bank
is signature-sorted and final source assignments are recomputed.
The capacity-separated incidence alignment minimizes the same auxiliary
tuple on the raw-site projection, then reads the actual port annotations.
Saved source assignments are retained whenever compatible; they are not
reselected to minimize post-allocation size.

The refinement pool contains unique signatures of original source classes
and the final greedy envelopes, sorted by signature; it does not include
every intermediate merge or synthesize new trees during a swap.
Of improving feasible swaps, choose
$(\mathcal J_{\rm trial},N(B_{\rm add})+L(B_{\rm add}),
\operatorname{sig}(B_{\rm add}),\text{removed position})$.
The bank size is unchanged, and every source is reassigned before scoring.
The reported setting uses no dimension-conditioned envelope variants,
capacity caps or mixed-integer refinement. Exact embedding feasibility is
not an assertion that the greedy objective is globally optimal.

\subsection{Reproduction commands}
\label{app:launch}
The following commands run from the repository root on a Linux CUDA host,
with the checkout and outputs on its data disk. Keep the supplied ordered equation
records and SHA-256 checks: four folds each contain 225 sources and
75 held-out equations, with the frozen 20-equation numerical subset per
domain. PDE construction uses all 300 sources. Use Python 3.12;
construction dependencies and sampling dependencies are installed into
separate environments because their symbolic-library versions differ.

\paragraph{Construct from sources}
The isolated builder environment uses the supplied locked requirements
(including SciPy 1.15.3, POT 0.9.6.post1 and Maude 1.6.0).
The example builds one held-out fold; replace the domain by
\texttt{physics}, \texttt{mathematics} or \texttt{biochemistry} for the
other folds. The command key \texttt{ks\_ies} denotes KS-IES; the archived alias \texttt{v2} remains compatible.
\begin{verbatim}
python3.12 -m venv .venv-build
.venv-build/bin/python -m pip install -r \
  structured_kan/structure_builder/requirements-locked.txt
export DOMAIN=symbolic_search
export RUN=structured_kan/data/results/reproduce_ksies
export FOLDS=structured_kan/data/equation_set/folds
.venv-build/bin/python -m structured_kan.scripts.build_catalogue \
  --method ks_ies --k 18 --workers 8 --threads 10 \
  --heldout-domain "$DOMAIN" \
  --source "$FOLDS/heldout_$DOMAIN/training225.json" \
  --output "$RUN/heldout_$DOMAIN"
\end{verbatim}
Each output directory must be new. Its \texttt{catalogue.json} contains
the entire bank, source hash and construction receipt. The same command
accepts \texttt{ted}, \texttt{fgw\_sum} or \texttt{acuos2} with the
published-core adapters in Section~\ref{sec:constructors}. The eight-worker
option parallelizes eligible preprocessing; KS-IES's greedy sequence
and the FGW outer loop remain ordered, not eight independent searches.
For a PDE bank use \texttt{--heldout-domain pde} and the source file
\texttt{structured\_kan/data/equation\_set/domain300/selected/}\allowbreak
\texttt{domain300\_with\_splits.json}.

\paragraph{Fit the frozen banks}
Use a CUDA-enabled PyTorch environment (PyTorch 2.7.0+cu128 in the
recorded experiments) and install the sampling lock file.
The preparation helper below only copies the declared settings into
fresh run configurations and checks input hashes; it neither samples
nor trains. Default inputs are the supplied frozen banks. To use a fresh
four-fold reconstruction, append \texttt{--catalogue-root "\$RUN"}; the
helper verifies the 225-source exclusions and replaces the bank hashes.
\begin{verbatim}
python3.12 -m venv .venv-train
.venv-train/bin/python -m pip install torch==2.7.0 \
  --index-url https://download.pytorch.org/whl/cu128
.venv-train/bin/python -m pip install -r \
  structured_kan/dataset/requirements-locked.txt
.venv-train/bin/python -m pip install networkx==3.3
.venv-train/bin/python paper/scripts/prepare_paper_run.py \
  --task transfer --name reproduce_transfer
.venv-train/bin/python -m structured_kan.scripts.train \
  --config reproduce_transfer_shard0.json --validate-only
.venv-train/bin/python -m structured_kan.scripts.train \
  --config reproduce_transfer_shard0.json
\end{verbatim}
Run \texttt{reproduce\_transfer\_shard1.json} on the second host (or after
shard 0 on one host). Together they cover all 80 equations, with two
worker processes per host and ten independent seeds per equation--builder
batch. Each seed obtains fresh training, validation and test sets of
10,000 points on that host. The configuration fixes standardization,
source-only component allocation, 50 outer L-BFGS calls, at most 20 inner
iterations per call and strong-Wolfe line search. It also saves model
checkpoints. For PDE-10, use the separate PINN entry point:
\begin{verbatim}
.venv-train/bin/python paper/scripts/prepare_paper_run.py \
  --task pde --name reproduce_pde
.venv-train/bin/python -m structured_kan.scripts.pde_benchmark \
  --config reproduce_pde.json
\end{verbatim}
The PDE configuration uses the supplied all-source bank and the residual,
boundary, initial and derivative conditions specified in
Section~\ref{sec:pde}. Do not substitute the regression demo or
pass a Transfer configuration to the PDE entry point.

\paragraph{Single-model examples}
For a readable entry point, the repository supplies executable notebooks
\texttt{examples/fit\_equation.ipynb} and
\texttt{examples/solve\_pde.ipynb}.
They use the project's standalone, single-model L-BFGS implementation,
with the conventional \texttt{optimizer.step(closure)} interface,
not \texttt{torch.optim.LBFGS} or the seed-batched controller.
Each notebook instantiates one frozen KS-IES skeleton
(\texttt{IAPB05} for the equation; \texttt{IAPB13} for heat), uses its source-derived component budgets,
and saves the specification, parameters and normalization statistics.
The examples do not replace the multi-candidate benchmark protocol above.
\begin{verbatim}
python -m pip install jupyterlab nbclient
jupyter lab examples/fit_equation.ipynb
jupyter lab examples/solve_pde.ipynb
\end{verbatim}
The equation example uses the Ces\`aro-equation case \texttt{eponymous\_144},
$f(x_0,x_1)=\exp(x_0/x_1)/x_1$, with its audited uniform input box and
training-only standardization. Its selected Dynamics/Mathematics-held-out skeleton
was built from the other 225 sources. This is a retrospectively chosen
successful illustration, with recorded ten-seed test GNMSE
$2.524\times10^{-9}$ and 202 trainable parameters, not an additional
unbiased benchmark result. The notebook records the result and bank hashes.
The PDE example solves
$u_t-0.1u_{xx}=0$ on $[0,1]^2$, with
$u(x,0)=\sin(\pi x)$ and $u(0,t)=u(1,t)=0$.
Its reference solution is
$u(x,t)=e^{-0.1\pi^2t}\sin(\pi x)$.
Only the PDE residual and prescribed initial/boundary values train the
model; exact interior values are used for checkpoint selection and testing.
This uses the all-source 300-equation bank and is a separate tutorial
problem, not an additional PDE-10 observation.
Both notebooks use one seed and 50 outer calls with at most 20 inner
iterations. The equation uses 10,000 points per split; heat uses 1,024
interior points. Equivalent
command-line entry points are
\texttt{python -m examples.fit\_equation} and
\texttt{python -m examples.solve\_pde}.

\paragraph{Resume and reproduce reporting}
Invoke the same training command to resume: completed equation--builder
results are retained. Do not run two controllers against the same output
directory. Inspect a stopped controller's recorded PID before removing a
stale lock; a result is complete only when all ten seeds are saved.
The main tables use raw seed-level MSE/NMSE, one configuration selected
by mean log validation NMSE across ten seeds, and no reporting floor.
The run-monitor summary retains a floored convenience field and is
\emph{not} the paper-table input. Recompute raw reporting from result files:
\begin{verbatim}
.venv-train/bin/python paper/scripts/report_paper_run.py \
  --runs structured_kan/data/results/reproduce_transfer_shard0 \
         structured_kan/data/results/reproduce_transfer_shard1 \
  --expected-equations 80 --output reproduce_transfer_raw.json
\end{verbatim}
For PDE use its single output directory and \texttt{--expected-equations 10}.
This command checks complete candidate/seed sets and duplicate identities
before aggregation. Independently, the exact stored tables can be regenerated
without remote access or training:
\begin{verbatim}
python paper/scripts/refresh_numerical_evidence.py \
  --replay paper/generated/numerical_final_1789128582
python paper/scripts/audit_ksies_specification.py \
  --output paper/generated/ksies_specification_20260911/audit.json
\end{verbatim}
The second command rechecks core/reserve/prior formulas against all four
frozen banks and the worked example; it does not rerun greedy construction.

\section{Numerical realization and benchmark details}
\subsection{Optional source-complexity annotations}
\label{app:complexity}
For the reported auxiliary policy, assign score $\kappa(f)=3$ to affine functions, 9 to squares, sine, cosine and their squared forms, and 15 to reciprocals and inverse squares. Unmarked nonlinear or composed functions receive 9. These are heuristic metadata, not approximation-error estimates or restrictions on learned maps. Assign sources to builders by source-side mismatch plus unused capacity. Recorded alignments associate unary functions with slots; exchangeable raw slots are complexity-ordered deterministically. For assigned set $\mathcal S_B$,
\begin{equation}
c_\phi=|\mathcal S_B|^{-1}\sum_{q\in\mathcal S_B}\kappa_{q,\phi}.
\end{equation}
An unmatched slot uses that source equation's own mean unary score. An unassigned finite representative uses the mean of source-equation means. The numerical policy rounds $c_\phi$ to the nearest of $\{3,9,15\}$, ties downward; this policy is separate from the annotation and can be replaced without changing the skeleton. No target formula or test value enters either pass.

\subsection{Geometry and initialization}
\label{app:realization}
Kernel centers are equally spaced between the first and 99th percentiles of incoming training activations; shared-map calibration pools the relevant occurrences. A zero-span interval is expanded by one at each endpoint. For span $L$, the width is $\max(10^{-3},0.2G^{2/3}L/(G-1))$. This calibration precedes optimization and remains frozen. Raw routes initially pick coordinates cyclically, with zero bias and off-diagonal weights, and trainable tensors receive seeded perturbations of scale 0.001. The source priors in Appendix~\ref{app:allocation} supply active/neutral unary affine bases. A shared tensor is perturbed once, not once per occurrence. Intermediate maps and the output map remain distinct.

Same-nominal-$G$ cubic splines have $G+3$ coefficients rather than the $G$ Gaussian coefficients used here. This accounting does not establish superiority at matched approximation error.

\subsection{Baseline conventions}
\label{app:baselines}
The MLP sweep uses dense affine layers, a common activation on hidden outputs and an affine scalar output. Its depth counts hidden layers. Fourier-MFN's product depth $L$ entails $L+1$ input-dependent sine filters and $L$ hidden affine/product transitions. Its frequency scale changes initialization. MultKAN widths $[a,b]$ denote additive and binary-multiplication outputs; these require $a+2b$ incoming subnodes. Cubic spline grids are uniform on $[-1,1]$ with order-three extension. Standardization does not bound inputs to that interval. Each edge combines a spline and SiLU base with trainable edge scales; frozen node/subnode affines and the disabled symbolic branch are excluded from trainable counts. Local-support evaluation was checked against the reference forward map and parameter gradients.

In preliminary PyKAN grid-refinement tests, a failed least-squares call was followed by a return of undefined \texttt{coef}. Retrying with a rank-revealing CPU solver such as \texttt{gelsd} is a practical workaround, but validating a general repair is outside this study. The reported MultKAN protocol therefore uses fixed grids and is not an evaluation of adaptive refinement.

\subsection{Equation-independent sparse-bank controls}
\label{app:discovery-controls}
The discovery-replacement study freezes two manual architecture grids before target fitting. Both compute
\begin{equation}
f_\theta(x)=a_{\rm out}\sum_{r=1}^{R}
\psi_r\!\left(\prod_{j=1}^{F}\phi_{rj}(z_{rj})\right)+b_{\rm out}.
\label{eq:manual-bank}
\end{equation}
Every $\phi_{rj}$ and $\psi_r$ is independently parameterized, with 15 kernel coefficients and a two-parameter affine part; centers and widths are calibrated on training activations and frozen. Only the final readout adds a separate two-parameter output affine. This places learned maps on both product-input and sum-input edges, as in the framework's grammar.

\paragraph{SOPNN-inspired bank}
Set the factor count $F=d$, $z_{rj}=x_j$ and sweep $R=1,\ldots,18$. The input coordinates are fixed, with no learned cross-coordinate projections. The parameter count is
\begin{equation}
P_{\rm SOPNN}=17R(d+1)+2.
\end{equation}
The sum-of-products family is inspired by \citet{lin2000sopnn}, but the frozen 18-way rank grid, Gaussian-affine maps, nonlinear branch-output maps and fitting procedure are this experiment's adaptations, not the original adaptive-growth method.

\paragraph{LRNN-inspired bank}
Set $z_{rj}=w_{rj}^{\mathsf T}x+b_{rj}$, with a private trainable affine for every factor, and cross $R\in\{1,2,3\}$ with $F\in\{1,\ldots,6\}$. This gives 18 candidates and
\begin{equation}
P_{\rm LRNN}=RF(d+1)+17R(F+1)+2.
\end{equation}
The design adapts the product-structured idea of \citet{maharaj2026product}; it does not reproduce native deep LRNNs. Residual factors are absorbed into the generic unary maps, an additional unary map acts on each branch output, and initialization and optimization follow this benchmark. Affine routes start at cyclic coordinates and remain fully trainable.

\paragraph{Fitting and audit}
Both banks use the sampling, standardization and optimizer settings of Section~\ref{sec:fit-budget}. The width rule is $0.2G^{2/3}$ and trainable core tensors receive the same 0.001 perturbation scale; output affines start at identity. All maps initially have identity affine parts before perturbation. No formula, coverage score or neural error enters either architecture grid. Training observations calibrate the fixed grids and fit parameters; validation subsequently selects one candidate.

The recount verifies all 2,880 control candidate records (28,800 seed fits) and all 1,440 KS-IES candidate records (14,400 seed fits), including configuration hashes, ten-seed completeness, parameter formulas and validation-based selection. Dataset definitions and recorded fitting settings match. Across the two selected controls, 80 equations, ten seeds and three splits, all 4,800 implied target variances (MSE/NMSE) agree with the KS-IES records within relative tolerance $10^{-9}$. This is a sampling consistency check, not a substitute for unavailable per-array hashes. Packed execution in the controls and source-dependent sharing, budgets and priors in KS-IES remain differences between the complete pipelines.

Per-domain outcomes and aggregation sensitivity are reported in Appendix~\ref{app:discovery-results}.

\subsection{PDE definitions and constraints}
\label{app:pde}
\begin{table}[!ht]
\centering
\setlength{\tabcolsep}{3pt}
\renewcommand{\arraystretch}{1.22}
\caption{Definition of the ten PDE tasks, in the same order as the
numerical results. Coordinate order is $(x,y,t)$ for the two heat
problems, $(x,y)$ for Laplace and Helmholtz, and $(x,t)$ otherwise.
All constants, forcings and traces are fixed across methods;
boundary/initial conditions are specified in the accompanying text.}
\label{tab:pde-definitions}
\begin{tabular}{@{}>{\raggedright\arraybackslash}p{0.24\linewidth}
                  >{\raggedright\arraybackslash}p{0.32\linewidth}
                  >{\raggedright\arraybackslash}p{0.40\linewidth}@{}}
\toprule
Problem and domain & PDE & Reference solution $u^*$\\\midrule
Linear advection\newline
$[-1,1]\times[0,1]$
& $u_t+u_x=0$
& $\sin\!\bigl(\pi(x-t)\bigr)$\\\addlinespace[4pt]
Viscous Burgers\newline
$[-1,1]\times[0,1]$
& $u_t+uu_x=0.1u_{xx}$
& $\tfrac12-\tfrac12\tanh\!\bigl(2.5(x-0.5t)\bigr)$\\\addlinespace[4pt]
Fisher--KPP\newline
$[-2,2]\times[0,1]$
& $u_t=0.1u_{xx}+u(1-u)$
& $\bigl(1+e^{x/\sqrt{0.6}-5t/6}\bigr)^{-2}$\\\addlinespace[4pt]
Anisotropic heat\newline
$[0,1]^3$
& $u_t=0.1u_{xx}+0.2u_{yy}$
& $e^{-0.9\pi^2t}\sin(\pi x)\sin(2\pi y)$\\\addlinespace[4pt]
Variable-coefficient heat\newline
$[0,1]^3$
& $u_t=a(x,y)(u_{xx}+u_{yy})+s_{\mathrm H}$
& $e^{-t}\sin(\pi xy)$\\\addlinespace[4pt]
Two-mode wave\newline
$[0,1]^2$
& $u_{tt}=4u_{xx}$
& $\begin{aligned}[t]
   &\sin(\pi x)\cos(2\pi t)\\[-2pt]
   &\quad+\tfrac12\sin(4\pi x)\cos(8\pi t)
   \end{aligned}$\\\addlinespace[4pt]
Laplace\newline
$[0,1]^2$
& $u_{xx}+u_{yy}=0$
& $\sin(\pi x)\sinh(\pi y)/\sinh(\pi)$\\\addlinespace[4pt]
Helmholtz $(k=4\pi)$\newline
$[0,1]^2$
& $-u_{xx}-u_{yy}-k^2u=s_{\mathrm K}$
& $\sin(kx)\sin(ky)$\\\addlinespace[4pt]
Allen--Cahn\newline
$[-2,2]\times[0,1]$
& $u_t=0.1u_{xx}+u-u^3$
& $\bigl(1+e^{\sqrt5x-1.5t}\bigr)^{-1}$\\\addlinespace[4pt]
KdV one-soliton\newline
$[-5,5]\times[0,1]$
& $u_t+6uu_x+u_{xxx}=0$
& $\tfrac12\operatorname{sech}^2\!\bigl((x-t)/2\bigr)$\\
\bottomrule
\end{tabular}
\end{table}

For variable-coefficient heat, $a(x,y)=1+x^2+y^2$ and
\begin{equation}
s_{\rm H}=\bigl[\pi^2(1+x^2+y^2)(x^2+y^2)-1\bigr]e^{-t}\sin(\pi xy).
\end{equation}
This is the displayed nondivergence-form operator. For Helmholtz, $s_{\rm K}=k^2\sin(kx)\sin(ky)$. All spatial value conditions equal the reference solution's boundary trace, except advection uses only its inflow boundary $x=-1$. Time-dependent problems use the exact initial trace at $t=0$; no terminal condition is imposed. Wave additionally uses $u_t(x,0)=0$. KdV additionally uses the exact derivative $u_x(5,t)$. Laplace and Helmholtz have spatial boundary data but no time or initial data.

Boundary samples are balanced across the applicable spatial faces. Input means/scales come from collocation points. Output mean/scale use prescribed boundary and initial values; if their standard deviation is below $10^{-6}$, use mean zero and scale one. Derivatives are taken after inverse normalization in physical coordinates. The residual coefficient is 0.01, and each separate constraint mean has coefficient one, all divided by $s_u^2$ as in Eq.~\eqref{eq:pde-loss}. These choices, including sample counts in Section~\ref{sec:pde}, are common across methods. All final candidate sweeps are complete.

\subsection{Illustration protocol}
\label{app:illustration}
Figure~\ref{fig:learned-network-comparison} uses $x_1\in[-\pi,\pi]$, $x_2\in[-1,1]$, training-statistic standardization and fixed architectures for readability, not sweep winners. The MLP activation is ReLU. Ten initialization/data seeds use 10,000 points per split and the declared 50-call L-BFGS budget; the first seed, 421, is plotted. FGW IAPB13 is merged from Dynamics/Mathematics + Biology/Chemistry + Symbolic regression, excluding Physics; its finite representative is the AK-neurons expression from BioModels BIOMD0000000627. Learned unary curves and variance-attribution opacities illustrate these models, not additional benchmark observations or exact symbolic recovery.

\section{Supplementary numerical and structural results}
\label{app:extended-results}
\subsection{Discovery replacement: extended results}
\label{app:discovery-results}
\begin{table}[htbp]
\centering\small
\setlength{\tabcolsep}{3pt}
\caption{Discovery replacement by domain. Each domain contains 20 complete equations; each method uses 18 candidates and ten seeds. $P$ is the mean selected trainable parameter count. All main errors are unfloored.}
\label{tab:discovery-domains}
\begin{tabular}{@{}lrrrrrr@{}}\toprule
&\multicolumn{2}{c}{KS-IES}&\multicolumn{2}{c}{LRNN-inspired}&\multicolumn{2}{c}{SOPNN-inspired}\\
\cmidrule(lr){2-3}\cmidrule(lr){4-5}\cmidrule(l){6-7}
Domain & GNMSE & $P$ & GNMSE & $P$ & GNMSE & $P$\\\midrule
\inputtable{generated/discovery_replacement_20260925/domain_rows.tex}
\bottomrule\end{tabular}
\end{table}

\paragraph{Sensitivity to very small errors}
With validation-selected architectures unchanged, applying a $10^{-10}$ floor to each seed's test NMSE before aggregation gives $1.802\times10^{-7}$ for KS-IES, $2.416\times10^{-7}$ for LRNN-inspired and $1.150\times10^{-5}$ for SOPNN-inspired. The main comparison remains unfloored. On Physics plus Symbolic regression alone, unfloored GNMSE is $6.856\times10^{-6}$ for KS-IES and $6.442\times10^{-6}$ for LRNN-inspired, with 20 wins each.
\FloatBarrier

\subsection{Exploratory associations}
\label{sec:audits}
On the completed 40-task Physics/Symbolic-regression cohort, after deduplicating designs, restricting raw routes to at least input dimension and controlling parameter rank within each equation, mean partial rank associations with log error are $-0.280$ for node count, $+0.124$ for mismatch and $-0.059$ for unused capacity. These weak post-hoc signals neither determine validation winners nor establish causal benefits of adding nodes. They motivate distinguishing structural compatibility from finite-capacity composition and optimizer behavior. The restriction is a sensitivity analysis, not a universal admissibility test based only on the number of named variables.
\subsection{Accuracy profiles}
\label{app:accuracy-profile}
\begin{table}[htbp]\centering
\caption{Percentage of Transfer-80 equations below each test-GNMSE threshold. Errors are not clipped or floored.}
\begin{tabular}{@{}lrrrrrr@{}}\toprule
Model & $10^{-12}$ & $10^{-10}$ & $10^{-8}$ & $10^{-6}$ & $10^{-4}$ & $10^{-2}$\\\midrule
\inputtable{generated/numerical_final_1789128582/main_cumulative_rows.tex}
\bottomrule\end{tabular}\end{table}
\section{Supplementary numerical comparisons}
\label{app:numerical-records}
This section compares alternative skeleton constructors and neural
baselines on all 80 Transfer equations. FGW, TED and ACUOS$^2$ are
instances of the Skeleton-KAN framework. These additional comparisons
use the same complete 80-equation cohort as the main KS-IES benchmark.

\subsection{Transfer-80 constructor comparison}
The six comparison methods in Table~\ref{tab:overall} completed all 14,400 fits each:
86,400 individual fits in total.
Their raw-data/RNG fingerprints match on all 80 equations. All twelve
skeleton sets contain exactly 18 distinct builders. The 80 numerical
targets have no equivalent class in their respective other-225 source
pools under the specified equivalence relation. No unfinished candidate
or unmatched target is included.
\begin{table}[htbp]\centering
\caption{Completed Transfer-80. Each equation selects one of 18 configurations
using ten-seed validation. Both geometric error measures are unfloored.
Parameters are means of selected models.}
\label{tab:overall}
\begin{tabular}{@{}lrrr@{}}\toprule
Method & Test GNMSE & Test GMSE & Parameters\\\midrule
\inputtable{generated/framework_20260910/overall_rows.tex}
\bottomrule\end{tabular}
\end{table}

Relative to MLP, FGW uses 257.72 times fewer parameters by ratio of means
with 6.778 times lower unfloored GNMSE. TED and ACU use 193.62 and 192.42 times
fewer parameters with 3.973 and 4.856 times lower GNMSE. These are
descriptive comparisons with this sweep, not estimates of minimum required
model size or statistical significance. Equation win/tie/loss counts against
MLP are 36/0/44 for FGW, 40/0/40 for TED and 41/0/39 for ACU.
The aggregate ratio is sensitive to very small residuals and need not
track the majority of equation wins. Table~\ref{tab:cumulative} therefore
pairs GNMSE with the cumulative fraction of equations below six error
thresholds. Skeleton variants reach below $10^{-8}$ on 38.8--40.0\% of
equations, versus 27.5\% for MLP. MLP instead leads at $10^{-6}$ and
$10^{-4}$. Thus the methods' accuracy profiles cross.

\begin{table}[htbp]\centering
\setlength{\tabcolsep}{3pt}
\caption{Transfer-80 geometric error and cumulative accuracy profile.
Percentages count equations whose ten-seed test GNMSE is strictly below
each threshold; all 80 equations are included. Errors are never clipped.
Bold denotes the smallest aggregate error or largest percentage, including ties.}
\label{tab:cumulative}
\begin{tabular}{@{}lrrrrrrr@{}}\toprule
Method & Test GNMSE & \multicolumn{6}{c}{Cumulative equations below threshold (\%)}\\
\cmidrule(l){3-8}
 & & $10^{-12}$ & $10^{-10}$ & $10^{-8}$ & $10^{-6}$ & $10^{-4}$ & $10^{-2}$\\\midrule
\inputtable{generated/framework_20260910/cumulative_threshold_rows.tex}
\bottomrule\end{tabular}
\end{table}

\begin{table}[htbp]\centering
\setlength{\tabcolsep}{3pt}
\caption{Unfloored per-domain test GNMSE on the same 20 completed equations per row.
FGW, TED and ACU are the corresponding Skeleton-KAN variants.}
\label{tab:domains}
\resizebox{\textwidth}{!}{%
\begin{tabular}{@{}lrrrrrr@{}}\toprule
Held-out domain & FGW & TED & ACUOS$^2$ & MLP & Fourier-MFN & MultKAN\\\midrule
\inputtable{generated/framework_20260910/domain_rows.tex}
\bottomrule\end{tabular}}
\end{table}

The accuracy--parameter tradeoff varies by domain. MLP has lower error on
Physics and Livermore. All three skeleton variants are better on Dynamics/Mathematics
and Biology/Chemistry. FGW has the smallest selected parameter mean in
every domain (Table~\ref{tab:domainparams}), but its Livermore error is
about 4.17 times the MLP error. Fourier-MFN also outperforms the three
skeleton variants on Physics. On Livermore, FGW is less accurate than
MultKAN but more accurate than Fourier-MFN; TED and ACU are more
accurate than those two baselines.
\begin{table}[htbp]\centering
\setlength{\tabcolsep}{3pt}
\caption{Mean selected trainable parameters on each completed 20-equation domain.}
\label{tab:domainparams}
\begin{tabular}{@{}lrrrrrr@{}}\toprule
Held-out domain & FGW & TED & ACUOS$^2$ & MLP & Fourier-MFN & MultKAN\\\midrule
\inputtable{generated/framework_20260910/domain_parameter_rows.tex}
\bottomrule\end{tabular}
\end{table}

\subsection{Completed neural baseline comparisons}
The MultKAN and Fourier-MFN comparisons include the same 20 equations
in each of the four held-out domains.
Relative to Fourier-MFN, FGW, TED and ACU achieve 15.34, 8.99 and
10.99 times lower aggregate GNMSE using 290.18, 218.01 and 216.66
times fewer selected parameters, respectively. Their equation-level
win/tie/loss counts are 45/0/35, 50/0/30 and 50/0/30.

Relative to the completed MultKAN sweep, the same skeleton variants
achieve 2,846.49, 1,668.35 and 2,039.39 times lower aggregate GNMSE
using 3.55, 2.67 and 2.65 times fewer selected parameters.
They win on 66, 69 and 69 of the 80 equations, respectively, with no ties.
These ratios describe the declared compact MultKAN sweep with fixed
spline grids, not an adaptive-grid MultKAN experiment or a reproduction
of the original KAN paper. They do not establish an inherent limitation
of KAN architectures.

\FloatBarrier
\subsection{Per-domain structural panels}
\label{app:structural-panels}
The same final structural evaluator is applied to every domain. The aggregate weights each held-out equation equally, while reference model sizes average the frozen bank at that domain's dimensions.
\begin{table}[!ht]\centering
\caption{All 75 held-out equations per domain, $K=18$. Mismatch and unused capacity use $M+U$ matching; coverage is existential. Edges count expanded occurrences. Distinct maps collapse nominal role identifiers before numerical budget/prior splitting.}
\setlength{\tabcolsep}{3pt}
\begin{tabular}{@{}lrrrrrrr@{}}\toprule
Constructor & Coverage \% & Mismatch & Unused & Total & Nodes & Edges & Maps\\\midrule
\inputtable{generated/framework_choices_20260910/structure_rows.tex}
\bottomrule\end{tabular}\end{table}

\FloatBarrier
\Needspace{12\baselineskip}
\subsection{PDE and structure-replacement details}
The following tables retain per-problem costs and errors rather than pooling PDE and Transfer observations. All candidate sets are complete.
\begin{table}[htbp]\centering
\caption{PDE-10 mean selected trainable parameters. Every entry uses a complete 18-candidate, ten-seed sweep.}
\begin{tabular}{@{}lrrrr@{}}\toprule
PDE problem & KS-IES & MLP & Fourier-MFN & MultKAN\\\midrule
\inputtable{generated/numerical_final_1789128582/pde_main_parameter_rows.tex}
\bottomrule\end{tabular}\end{table}
\begin{table}[htbp]\centering
\caption{Constructor choices within the framework: unfloored test GNMSE on PDE-10, with complete matched sweeps.}
\begin{tabular}{@{}lrrrr@{}}\toprule
PDE problem & KS-IES & FGW & TED & ACUOS$^2$\\\midrule
\inputtable{generated/numerical_final_1789128582/pde_constructor_case_rows.tex}
\bottomrule\end{tabular}\end{table}
\begin{table}[htbp]\centering
\caption{SMPF structure replacement by domain on the same complete Transfer-80 benchmark.}
\begin{tabular}{@{}lrrr@{}}\toprule
Held-out domain & $n$ & KS-IES & SMPF structure\\\midrule
\inputtable{generated/numerical_final_1789128582/smpf_domain_rows.tex}
\bottomrule\end{tabular}\end{table}
\begin{table}[htbp]\centering
\caption{SMPF structure replacement on PDE-10, with complete 18-candidate, ten-seed sweeps.}
\begin{tabular}{@{}lrr@{}}\toprule
PDE problem & KS-IES & SMPF structure\\\midrule
\inputtable{generated/numerical_final_1789128582/pde_smpf_rows.tex}
\bottomrule\end{tabular}\end{table}
\FloatBarrier
\section{Forward-operation derivation and audit}
\label{app:forward-ops}
All counts below concern one sample and one forward evaluation of the
selected scalar-output model. Additions, subtractions, multiplications
and divisions each count as one arithmetic FLOP; a fused multiply--add
counts as two. Exponentials, sine, tanh, SiLU and floor are separate
evaluation counts. Comparisons, indexing, gathers, memory traffic and
sample-independent setup of frozen geometry are excluded. We count the
written reference computation, not instructions after compiler fusion
or constant folding. Consequently these are reproducible algebraic cost
estimates, not measured GPU instruction counts or latency predictions.

\subsection{Skeleton-KAN}
For the reported kernel,
$k(z;\mu,\sigma)=\exp[-\tfrac12((z-\mu)/\sigma)^2]$,
each component uses a subtraction, division, square and multiplication
by $-\tfrac12$, plus one exponential. Weighting and summing $G$ components
costs $2G-1$ operations; $az+b$ and its addition to that sum cost three.
Thus the map costs
\begin{equation}
C_\phi(G)=6G+2,\qquad T_{\exp,\phi}(G)=G.
\label{eq:gaussian-cost}
\end{equation}
This is a cost for the chosen realization, not a restriction of the
framework to this kernel. Precomputing $-1/(2\sigma^2)$ would change the
arithmetic formula; that alternative rewrite is not used in this audit.

Every raw route costs $d$ multiplications and $d$ additions including
its bias. A node with $m$ children costs $m-1$ additions or products
after its incoming maps. The output map is an explicit unary wrapper
with zero reduction cost, not an omitted extra edge. Hence
\begin{equation}
F(B,d)=2dR_B+\sum_{e\in\mathcal E_B}C_\phi(G_e)+\sum_v(m_v-1),
\label{eq:forward-cost}
\end{equation}
where $\mathcal E_B$ includes all map occurrences and the output map.
For one rooted tree with $R_B$ raw leaves,
$\sum_v(m_v-1)=R_B-1$. Shared parameters are counted once in storage
but once per occurrence in evaluation: maps with shared parameters
still require separate evaluation at different inputs.

\subsection{MLP and Fourier-MFN}
A dense affine layer with $n$ inputs and $m$ outputs uses $2nm$ FLOPs,
including its biases. For an MLP with $L$ hidden layers of width $H$,
input dimension $d$ and scalar output,
\begin{equation}
F_{\rm MLP}=2\bigl[dH+(L-1)H^2+H\bigr],
\qquad T_{\rm activation}=LH.
\end{equation}
The activation is the validation-selected tanh or SiLU; their evaluation
counts are kept separate. For varying widths, sum $2n_\ell n_{\ell+1}$
over dense layers and count activations at hidden outputs.

Fourier-MFN has $L+1$ input-dependent sine filters, $L$ dense hidden
transitions and $L$ elementwise products, followed by a scalar affine
output. Its implemented recurrence therefore costs
\begin{equation}
F_{\rm MFN}=2\bigl[(L+1)dH+LH^2+H\bigr]+LH,
\qquad T_{\sin}=(L+1)H.
\end{equation}
The input-scale hyperparameter changes initialization, not this operation
count. These expressions are evaluated using each selected architecture,
not the largest width or a mean architecture substituted into the formula.

\subsection{KAN and MultKAN}
Write a MultKAN layer's input width as $n$, its next additive and binary
multiplication-node counts as $a$ and $b$, and define
$m=a+2b$ incoming subnodes and $o=a+b$ outgoing nodes. Its dense
edge count is $nm$, not $no$. With a cubic spline on $G$ intervals,
the experiment has $G+3$ spline coefficients and two trainable scales
per edge, hence $nm(G+5)$ trainable scalars per layer. Frozen masks
and node/subnode affines do not contribute trainable parameters, but
their multiplications and additions remain in the reference forward cost.

The optimized implementation evaluates local support: four spline
coefficients per input--subnode pair, not all $G+3$. The compact
Cox--de Boor recurrence computes $6+5+4$ entries. Each entry uses two
knot differences, two numerator differences, two divisions, two products
and one addition, costing $9(6+5+4)=135$ operations per input coordinate.
Finding the uniform-grid interval costs two arithmetic operations and
one floor. Basis evaluation is shared across outgoing subnodes for a
given input coordinate. The remaining operations are:
\begin{itemize}[leftmargin=*,itemsep=2pt]
\item Four coefficient masks, four weighted spline terms and three
summation additions: $11nm$.
\item Base/spline scaling, addition and edge mask: $4nm$; input reduction:
$m(n-1)$.
\item Subnode affines: $2m$; binary multiplication nodes: $b$;
output-node affines: $2o$.
\end{itemize}
Together, the implemented uniform-grid layer has
\begin{equation}
F_{\rm MultKAN,local}=137n+16nm+m+2o+b,
\quad T_{\rm SiLU}=n,\quad T_{\rm floor}=n.
\label{eq:multkan-local-cost}
\end{equation}
All layer costs are summed. Pure additive KAN is the case $b=0$,
$m=o=a$. This gives its layer formula without inventing a separate
selected-KAN result that was not run. The frozen experimental grids
are initialized uniformly and are not updated during fitting.

For comparison, evaluating all spline basis functions by the conventional
global recurrence would cost $n(21G+84)$ for the basis and produce
\begin{equation}
F_{\rm MultKAN,global}
=n(21G+84)+(2G+10)nm+m+2o+b.
\end{equation}
Here the two fixed-knot denominator differences are computed once per
basis entry, not once per sample; they are excluded as geometry setup.
The local-support calculation instead gathers knots by each sample's interval and
forms the differences on those gathered arrays. The global formula is
not the implementation used for the benchmark. In particular,
larger $G$ increases storage and affects indexing/memory behavior but
does not increase the number of locally active cubic coefficients.

\subsection{Selected-model aggregation and scope}
Costs use the same validation-selected models and complete 80-equation benchmark
as the main comparison. KS-IES uses its realized component budgets and
edge occurrences. For a finite-representative model without sharing,
parameter count $P$, input dimension $d$, raw-route count $R$ and edge
count $E$ determine the budget sum:
\begin{equation}
\sum_e G_e=P-(d+1)R-2E.
\end{equation}
Map cost is linear in $G_e$, so this sum suffices without assuming
uniform budgets. Neural-baseline costs use the selected widths, depths,
activations and grids. Means are computed after each model's cost;
shared maps are counted at every evaluated occurrence.

A batch of $B$ samples multiplies these counts by $B$, and ten seed
models by ten when their structures agree. These forward counts exclude
backpropagation, line searches, optimizer updates, candidate screening,
synthesis and PDE input derivatives; they do not determine training-time
or wall-clock ratios.

\section{Untested extension}
\subsection{Future work: multi-output skeleton layers}
\label{sec:future-skeleton-layers}
The scalar experiments motivate a different use of the frozen skeleton
bank: a trainable layer with arbitrary positive input and output dimensions,
rather than a separate candidate search for each scalar prediction task.
Given $\mathcal C=\{B_1,\ldots,B_K\}$, with $K=18$ in the present framework,
one such extension is
\begin{equation}
\operatorname{SkeletonLayer}_{d_{\rm in},d_{\rm out}}(x)
=\operatorname{concat}_{j=0}^{d_{\rm out}-1}
f^{(d_{\rm in})}_{B_{1+(j\bmod K)},\,\theta_j}(x)
\in\R^{d_{\rm out}},\qquad x\in\R^{d_{\rm in}}.
\label{eq:skeleton-layer}
\end{equation}
Each output channel materializes one scalar skeleton with affine input
routes adapted to $d_{\rm in}$. The assignment cycles through the fixed
bank, stopping after exactly $d_{\rm out}$ channels; the final cycle may
be partial. Skeletons repeat, but their parameter sets $\theta_j$ are
independent across channels. Source-role sharing may remain within a
channel, without tying parameters between repeated instances.

All channels would train jointly through a downstream loss, and layers
could be stacked by matching adjacent output and input dimensions.
Here $K$ specifies the number of structural templates, not a restriction
on network width. The cyclic assignment requires no $K$-way candidate
search per output. For a fixed input dimension, bank and per-map component
budgets, forward computation is the sum of the channel costs and grows
approximately linearly with output width; the cost per channel depends
on its assigned skeleton.

The open question is whether these structured channels supply enough
useful computation to reduce the width or depth required elsewhere in a
network. A skeleton channel can cost more than an affine-plus-activation
unit, so scalar parameter efficiency does not establish an advantage for
stacked layers. Future experiments should compare accuracy, total
parameters, forward operations and training time, including the effects
of repeated-template allocation and changing hidden-feature
distributions. This layer construction is a proposed extension, not an
architecture evaluated in the present benchmarks.

\FloatBarrier
\needspace{6\baselineskip}
\section*{Declaration of generative AI use}
During the preparation of this work, the author used OpenAI Codex in order to
assist with manuscript drafting and editing. After using this tool/service,
the author reviewed and edited the content as needed and takes full
responsibility for the content of the published article.

\end{document}